\documentclass[11pt]{article}

\usepackage[preprint]{acl}
\usepackage{enumitem}
\usepackage{times}
\usepackage{latexsym}

\usepackage[T1]{fontenc}

\usepackage[utf8]{inputenc}

\usepackage{microtype}

\usepackage{inconsolata}

\usepackage{graphicx}
\usepackage{multirow}
\usepackage{booktabs}
\usepackage{array}
\usepackage{siunitx}
\usepackage{wrapfig}
\usepackage{amsmath}
\usepackage{amssymb}
\usepackage{pifont}
\usepackage[table]{xcolor}
\usepackage{dblfloatfix}
\usepackage{marvosym}

\newcommand{\cmark}{\textcolor{green!50!black}{\ding{51}}}

\usepackage[most]{tcolorbox}
\newtcolorbox{takeaway}{
  colback=blue!5,
  colframe=blue!50!black,
  boxrule=0.5pt,
  arc=2pt,
  left=6pt, right=6pt, top=2pt, bottom=2pt,
  enhanced,
  breakable
}

\newcolumntype{C}[1]{>{\centering\arraybackslash}p{#1}}

\title{LoRA Parameter Generation: What Works and What Comes Next}

\author{Chenjia Li \\
  Auburn University  \\
  \texttt{chl0045@auburn.edu} \\\And
  Zhou Yu \\
  Columbia University \\
  \texttt{zy2461@columbia.edu} \\\AND
  Yusen Zhang\textsuperscript{\Letter}\\
  Columbia University \\
  \texttt{yz5296@columbia.edu} \\\And
  Jiaqi Wang\textsuperscript{\Letter} \\
  Auburn University \\
  \texttt{jqwang@auburn.edu} \\}

\begin{document}
\maketitle
\begin{abstract}
LoRA generation has recently emerged as an approach to language model adaptation, producing LoRA adapters from natural language descriptions in a single forward pass without per-task training.
Despite recent progress, the capabilities and limitations of existing LoRA generation methods remain insufficiently understood. Therefore, a systematic analysis is timely to clarify what existing methods can achieve and inform future research.
In this work, we systematically investigate and curate five typical LoRA generation methods across both task-level and context-level settings, evaluating their performance and efficiency against five created baselines, showcasing the critical issues with current LoRA generators.
Our analysis yields four findings: 
(1) task- and context-level LoRA generation achieve performance comparable to task-specific SFT on seen tasks and to context distillation at substantially lower adaptation costs.
(2) current LoRA generation methods show limited generalization to unseen tasks.
(3) we find that training on more diverse task combinations can improve generalization to unseen tasks.
(4) task-condition following should be taken into consideration when we evaluate LoRA generation.
\footnote{Our code is available at \url{https://github.com/ResurrectionV/LoRAGenAnalysis}.}
\footnote{$^\text{\Letter}$ Equal corresponding authors.} 
\end{abstract}
\section{Introduction}
\label{sec:intro}
Large language models (LLMs) have been widely trained to adapt to new tasks. A standard approach to model adaptation is fine-tuning on downstream datasets~\citep{T5jmlr,instructgpt}, whereas parameter-efficient methods such as low-rank adaptation (LoRA)~\citep{hu2022lora} reduce its cost by updating a small subset of parameters. 
However, LoRA still requires preparing task-specific data and optimizing new model weights, making adaptation costly as the number of tasks grows. 
Thus, LoRA generation offers an alternative by generating adapter weights directly from natural language descriptions~\citep{dnd,t2l}, reducing costly data preparation and training. 

Recent LoRA generation methods fall into two settings: \textbf{Task-level}~\citep{dnd,t2l,huang2026loragen} generation produces an adapter from a task description or data samples; \textbf{Context-level}~\citep{shine,genadapter} generation encodes a context into adapter weights, allowing the model to answer questions about it without the context in the prompt.
However, two gaps limit the understanding of current LoRA generation. First, existing methods often evaluate on the narrow settings, comparing with limited methods  on fragmented datasets, failing to draw the comprehensive conclusion on progress of methods. Second, no existing study systematically examines where LoRA generation works and where it fails, leaving it unclear what to study next.
A systematic analysis of LoRA generation is therefore both timely and essential to answer one central question: \emph{where does current LoRA generation already work, and what should come next?}
To answer this question, we conduct a systematic analysis of representative LoRA generation methods against selected established baselines. We organize existing methods into task-level and context-level settings and, within each setting, select methods that cover the main design choices.
At the task level, we evaluate and analyze T2L~\citep{t2l}, DnD~\citep{dnd}, and LoRAGen~\citep{huang2026loragen}. We train them with Qwen3-1.7B-Base~\citep{qwen3} on 3 math reasoning~\citep{gsm8k}, 5 commonsense reasoning~\citep{Bhagavatula2020Abductive}, and 12 coding~\citep{xu2025kodcode}, and 220 SNI~\citep{sni} tasks, comparing them with strong baselines, including task-specific SFT and 5-shot in-context learning (ICL).
At the context level, Generative Adapter (GA)~\citep{genadapter} generates the adapter of each layer independently, while SHINE~\citep{shine} exchanges information across layers during generation. We evaluate GA with Mistral-7B~\citep{mistral7b} and SHINE with Qwen3-8B~\citep{qwen3} on single-hop~\citep{squad} , multi-hop~\citep{trivedi2022musique} , and long-context QA, and compare them with baselines of in-context inference, retrieval-augmented generation (RAG)~\citep{rag}, and context distillation (CD)~\citep{snell2022learning}.
Our analysis shows that LoRA generation can achieve effective adaptation at lower costs. On seen tasks, the best task-level generator achieves 70.2\% average performance, approaching the 71.2\% of task-specific SFT, while context-level methods achieve performance comparable to context distillation in most settings. In terms of efficiency, the cost of training a LoRA generator becomes more favorable relative to repeated task-specific SFT as the number of tasks increases, and context-level methods maintain nearly constant storage and test-time GPU memory requirements across different context lengths. 
Despite these results, generalization to unseen tasks remains limited, with the best generator achieving 54.1\% on 36 unseen SNI tasks compared with 77.7\% for task-specific SFT. Our task-density experiments show improved generalization with more diverse training-task compositions, as LoRAGen's accuracy increases from 71.7\% to 94.0\% when the number of training tasks grows from 70 to 229. Beyond generalization, our results also point to limitations in current evaluation, where downstream task performance does not fully capture whether generated adapters are aligned with their conditioning tasks. 

We summarize our contributions as follows: 

\begin{itemize}[leftmargin=3mm, itemsep=-1.5mm, topsep = -1.3mm]
    \item We provide a systematic analysis of task-level and context-level LoRA generation against strong baselines. 
    \item We show that LoRA generation can approach task-specific SFT and context distillation at substantially lower adaptation costs.
    \item We analyze two limitations of current LoRA generation in generalizing to unseen tasks and evaluating task-condition following alongside downstream performance, and discuss possible directions for future research.
\end{itemize}

\section{Related Work}
\label{sec:related}
In this section, we review related work on hypernetworks and LoRA parameter generation (at the task and context levels) in \S\ref{rw:hypernet} and \S\ref{rw:loragen}, respectively.

\subsection{Hypernetworks}
\label{rw:hypernet}
Hypernetworks~\citep{ha2017hypernetworks} generate the weights of a target network from an input representation. In parameter-efficient fine-tuning, a shared hypernetwork generates adapters from task embeddings~\citep{karimi-mahabadi-etal-2021-parameter}, and later work conditions the generation on task instructions~\citep{ivison-etal-2023-hint} or few-shot examples~\citep{phang2023hypertuning}. LoRA generation extends this design to LLMs and generates a standalone LoRA adapter from a task description, data samples, or a document~\citep{t2l, dnd, doc2lora}. Hypernetworks show strong potential for fast adaptation, but their capability for LLM adaptation remains underexplored.

\vspace{-2mm}
\subsection{LoRA Parameter Generation}
\label{rw:loragen}

\noindent\textbf{Task-level LoRA Generation.}
Task-level methods generate LoRA adapters from task descriptions or data samples without task-specific optimization. T2L~\citep{t2l}, ORAL~\citep{oral}, and ICM-LoRA~\citep{icmlora} use task descriptions as conditioning inputs, while DnD~\citep{dnd} conditions on task-specific data samples. 
In addition, these methods use different objectives to train their generators. For example, T2L can be trained using downstream SFT loss, DnD and ICM-LoRA minimize the difference between generated and trained LoRA parameters, and LoRAGen matches the direction and magnitude of their weight updates.

\noindent\textbf{Context-level LoRA Generation.}
Context-level methods encode input contexts into LoRA adapter weights in a single forward pass. Existing context-level methods differ in whether information is exchanged across layers during generation. 
Generative Adapter~\citep{genadapter} generates LoRA weights each layer independently, whereas SHINE~\citep{shine} and Doc-to-LoRA~\citep{doc2lora} generate LoRA weights with information exchange across layers.

Although these methods offer different approaches to LoRA generation, inconsistencies in experimental settings make it difficult to assess their effectiveness, motivating our analysis to identify where they succeed and where they fail.
\section{Preliminaries}
\label{sec:prelim}

We study LoRA generation as a way to obtain an adapter for a new task or document without training on it. This section defines the problem (\S\ref{prelim:formulation}), the objectives used to train generators (\S\ref{prelim:objectives}), the two settings we analyze (\S\ref{prelim:levels}), and the principles behind our choice of methods and baselines (\S\ref{prelim:principles}).

\subsection{Problem Formulation}
\label{prelim:formulation}
LoRA parameter generation maps conditioning information $c$ to
adapter parameters for a frozen pretrained LLM. A generator $G_\phi$, with trainable parameters $\phi$, produces LoRA adapter parameters
\begin{equation}
\hat{\theta} = G_\phi(c).
\label{eq:gen}
\end{equation}
The generated adapter is applied to the LLM to perform the task
specified by $c$ or answer queries using the information provided
by $c$. For a new condition, the generator produces an adapter without additional gradient-based optimization.

\subsection{Task-level and Context-level Generation}
\label{prelim:levels}
We distinguish two settings according to the information represented
by the condition $c$.

\noindent\textbf{Task-level.} 
The generator receives a condition $c$ describing the target task, such as a task description (e.g., \textit{``Solve arithmetic word problems''}) or data samples drawn from the target task dataset (e.g., \textit{a batch of arithmetic word problems}), and produces an adapter that adapts the LLM to that task.

\noindent\textbf{Context-level.}
The generator receives a document as condition $c$ and produces an adapter that enables the LLM to answer queries about it without including the document in the prompt.
For example, an adapter generated from a meeting transcript allows the LLM to answer questions such as \textit{``What deadline was agreed upon?''} using information encoded in the LoRA adapter.

\subsection{Training Objectives}
\label{prelim:objectives}
Existing methods train LoRA generators in three ways, using parameter reconstruction, weight-space supervision, or downstream task loss.
Parameter reconstruction and weight-space supervision use condition--adapter pairs $\{(c_i,\theta_i)\}_{i=1}^{N}$, where $\theta_i$ contains the reference LoRA factors $(A_{i,\ell,m},B_{i,\ell,m})$ for each adapted module $m$ (e.g., \textit{query, key, or value projections}) in layer $\ell$. These factors induce the weight update
$\Delta W_{i,\ell,m}=B_{i,\ell,m}A_{i,\ell,m}$.
Downstream loss uses a dataset $\mathcal{D}_i$ associated
with each condition $c_i$, where each pair
$(x,y)\in\mathcal{D}_i$ consists of an input $x$ to the adapted LLM and a target output $y$.

\noindent\textbf{Parameter reconstruction.}
The generator learns to reproduce the reference adapter by directly matching its LoRA factors $A_{i,\ell,m}$ and $B_{i,\ell,m}$: \begin{equation} \mathcal{L}_{\text{Recon}} = \sum_i \big\|G_\phi(c_i)-\theta_i\big\|_2^2, \label{eq:recon} \end{equation} where $\|\cdot\|_2^2$ sums squared differences over all corresponding LoRA parameters.

\noindent\textbf{Weight-space supervision.}
Rather than reconstructing the LoRA factors individually, this objective compares the weight updates they produce. 
The generated adapter $\hat{\theta}_i$ induces the corresponding weight update $\hat{\Delta W}_{i,\ell,m}$ for module $m$ in layer $\ell$. The loss is
\begin{equation} \mathcal{L}_{\mathrm{Weight}} = \sum_i \sum_\ell \sum_m d\big(\hat{\Delta W}_{i,\ell,m},\Delta W_{i,\ell,m}\big), \label{eq:weight} \end{equation} 
where $d$ measures the discrepancy between the updates. LoRAGen~\citep{huang2026loragen} uses this supervision during autoencoder training, combining a direction loss that aligns their directions with a spectral loss that matches their leading singular values. This objective is invariant to equivalent LoRA factorizations.

\noindent\textbf{Downstream loss.}
The generator is trained through the outputs of the frozen LLM
equipped with the generated adapter, without requiring reference
adapters:
\begin{equation}
\mathcal{L}_{\text{Task}}
= -\sum_i \sum_{(x,y)\in\mathcal{D}_i}
\log p\big(y\mid x;\,G_\phi(c_i)\big),
\label{eq:task} 
\end{equation}
where $p$ is the conditional output distribution of the adapted LLM, and the log-likelihood is summed over the target tokens.
This objective applies to both task-level and context-level generation. 

\subsection{Selection Principles}
\label{prelim:principles}

We select representative methods that cover the main design choices in existing LoRA generation approaches. 
At the task level, T2L~\citep{t2l} and LoRAGen~\citep{huang2026loragen} use task descriptions as conditioning inputs, whereas DnD~\citep{dnd} uses data samples. 
These methods represent three training objectives used in LoRA generation, with DnD minimizing the difference between generated and trained LoRA parameters (Eq.~\ref{eq:recon}), LoRAGen matching the direction and magnitude of full weight updates (Eq.~\ref{eq:weight}), and T2L using downstream SFT loss (Eq.~\ref{eq:task}).
At the context level, we select Generative Adapter~\citep{genadapter} and SHINE~\citep{shine} to compare methods with and without cross-layer information exchange during LoRA generation.
\section{Experimental Setup}
\label{sec:exp_setup}

We select diverse datasets spanning a broad range of tasks to assess the versatility of LoRA generation. We compare existing methods against competitive adaptation baselines to provide meaningful comparisons of performance and efficiency.
\noindent\textbf{Datasets.} For task-level generation, we select benchmarks covering mathematical reasoning~\citep{gsm8k}, commonsense reasoning~\citep{Bhagavatula2020Abductive}, and code generation~\citep{xu2025kodcode} to evaluate adaptation across different task types.
We also use Super-Natural Instructions (SNI)~\citep{sni} to study generalization across a large number of tasks, and construct a set of structured tasks from DBpedia~\citep{dbpedia-class} to analyze how training-task density relates to generalization.
For context-level generation, we use SQuAD~\citep{squad} for single-hop QA, MuSiQue~\citep{trivedi2022musique} for multi-hop QA, and SQuAD-N with 2K-token contexts for long-context QA.

\noindent\textbf{Models.} We use Qwen3-1.7B-Base~\citep{qwen3} for task-level experiments. For context-level experiments, we use Qwen3-8B~\citep{qwen3} with SHINE and Mistral-7B-Instruct-v0.2~\citep{mistral7b} with Generative Adapter.

\noindent\textbf{Baselines.} For task-level generation, we compare against the base model, task-specific SFT, and 5-shot ICL. For context-level generation, we use In-Context, RAG~\citep{rag}, and Context Distillation (CD)~\citep{snell2022learning} as baselines.

\noindent\textbf{Setup Details.}
We evaluate downstream performance using accuracy for classification and mathematical reasoning, ROUGE-L for CommonGen, pass@1 for code generation, exact match for SNI, and answer F1 for context-level QA. For efficiency, we report FLOPs, time to first token (TTFT), storage footprint, and peak GPU memory.
For task-level evaluation, T2L and LoRAGen use 50 task descriptions per task, with 30 for training, 10 for validation, and 10 unseen for testing. DnD uses 10 independently sampled batches of 128 unlabeled test samples. We report mean$\pm$std across 3 training seeds and 10 conditioning inputs per seed, using task descriptions or batches of data samples depending on the method. For 5-shot ICL, we use 10 sets of question-answer demonstrations to compute mean$\pm$std. All methods are evaluated on the full test sets using greedy decoding.
For context-level evaluation, we use RAG with retrieval and reranking, selecting the retrieval depth from $k\in\{1,2,3,5,10,20\}$ based on validation performance. Context distillation (CD) uses 300 synthetic questions generated by Qwen and 150 training steps per context.

\section{What Works}
%
\begin{table*}[!t]
\centering
\small
\setlength{\tabcolsep}{5pt}
\renewcommand{\arraystretch}{1.1}
\resizebox{\textwidth}{!}{
\begin{tabular}{l ccc ccccc c c}
\toprule
\multirow{3}{*}{\textbf{Method}}
& \multicolumn{3}{c}{\textbf{Math}}
& \multicolumn{5}{c}{\textbf{Commonsense}}
& \multicolumn{1}{c}{\textbf{Code}}
& \multirow{3}{*}{\textbf{Avg.}} \\
\cmidrule(lr){2-4} \cmidrule(lr){5-9} \cmidrule(lr){10-10}
& GSM8K & MATH & MathQA & ART & PIQA & ECQA & e-SNLI & CommonGen & KodCode & \\
& \textit{Acc. (\%)}
& \textit{Acc. (\%)}
& \textit{Acc. (\%)}
& \textit{Acc. (\%)}
& \textit{Acc. (\%)}
& \textit{Acc. (\%)}
& \textit{Acc. (\%)}
& \textit{ROUGE-L (\%)}
& \textit{Pass@1 (\%)}
& \\
\midrule
Base
& 73.42 & 51.81 & 43.80 & 65.99 & 41.73 & 38.70 & 57.03 & 22.02 & 22.20 & 46.30 \\
SFT
& 79.27 & 66.10 & 74.30 & 79.77 & 84.22 & 73.56 & 89.43 & 53.42 & 40.70 & 71.20 \\
ICL (5-shot)
& 76.10{\tiny$\pm$2.31} & 62.99{\tiny$\pm$0.81} & 67.62{\tiny$\pm$3.94} & 70.40{\tiny$\pm$0.71} & 78.47{\tiny$\pm$0.79} & 64.12{\tiny$\pm$4.90} & 81.06{\tiny$\pm$4.12} & 48.71{\tiny$\pm$0.75} & 25.46{\tiny$\pm$1.03} & 63.88 \\
DnD
& 76.10{\tiny$\pm$0.44} & 56.76{\tiny$\pm$0.27} & 50.22{\tiny$\pm$0.26} & 70.27{\tiny$\pm$0.20} & 80.24{\tiny$\pm$0.17} & 66.63{\tiny$\pm$0.17} & 68.53{\tiny$\pm$0.27} & 37.96{\tiny$\pm$0.12} & 36.82{\tiny$\pm$0.07} & 60.39 \\
T2L
& \textbf{76.98}{\tiny$\pm$0.73} & \underline{63.74}{\tiny$\pm$0.54} & \underline{68.38}{\tiny$\pm$1.38} & \underline{78.24}{\tiny$\pm$0.32} & \textbf{83.43}{\tiny$\pm$0.27} & \underline{71.61}{\tiny$\pm$0.87} & \underline{87.29}{\tiny$\pm$0.22} & \underline{52.63}{\tiny$\pm$0.29} & \underline{38.73}{\tiny$\pm$0.28} & \underline{69.00} \\
LoRAGen
& \underline{76.80}{\tiny$\pm$0.41} & \textbf{65.15}{\tiny$\pm$0.24} & \textbf{72.24}{\tiny$\pm$0.86} & \textbf{79.39}{\tiny$\pm$0.34} & \underline{83.36}{\tiny$\pm$0.17} & \textbf{72.51}{\tiny$\pm$0.52} & \textbf{89.14}{\tiny$\pm$0.11} & \textbf{53.27}{\tiny$\pm$0.43} & \textbf{40.29}{\tiny$\pm$0.11} & \textbf{70.24} \\
\bottomrule
\end{tabular}
}
\caption{
\textbf{Task-level LoRA generation on Qwen3-1.7B-Base across 20 seen tasks.}
We report mean$\pm$std across 10 unseen prompts and 3 training seeds.
Bold and underline mark the best and second-best results excluding Base and SFT.
The KodCode result averages 12 subsets, with individual results reported in Appendix~\ref{app:tlseenkod}.
\textit{T2L and LoRAGen approach task-specific SFT performance and consistently outperform 5-shot ICL across the seen tasks.}
}
\vspace{-3mm}
\label{tab:task_level_seen}
\end{table*}


We first ask whether current LoRA generation can provide effective task adaptation and context encoding at lower computational and storage costs than existing methods. We evaluate adaptation to seen tasks against SFT and ICL (\S\ref{work:indis}), encoding new contexts into LoRA adapters against RAG, ICL, context distillation (\S\ref{work:context}), and computational and storage costs at both task and context levels (\S\ref{work:efficiency}).

\subsection{Task-Level Adaptation on Seen Tasks}
\label{work:indis}

Table~\ref{tab:task_level_seen} evaluates task-level adaptation on 20 tasks seen during generator training, comparing generated LoRAs with the base model, task-specific SFT, and 5-shot ICL.

\noindent\textbf{Generated LoRAs approach task-specific SFT performance.}
Across the seen tasks, T2L and LoRAGen achieve performance close to task-specific SFT and outperform 5-shot ICL, while DnD still improves substantially over the base model. 
Compared with task-specific SFT, T2L and LoRAGen reach similar average performance, scoring 69.00\% and 70.24\% versus 71.20\% for SFT. The 5-shot ICL results further show that generated adapters provide more effective task adaptation than a small set of in-context examples, with T2L and LoRAGen improving average performance by 5.12\% and 6.36\%, respectively. DnD does not reach the performance of ICL, yet it improves over the base model by 14.09\% on average.

\noindent\textbf{LoRA generation demonstrates consistent performance across unseen prompts.}
Across 10 unseen prompts, LoRA generation produces adapters with consistent performance on the same task. Performance standard deviations remain below 0.5\% for DnD, 1.4\% for T2L, and 0.9\% for LoRAGen. In comparison, ICL is more sensitive to the choice of demonstrations, with standard deviations reaching 4.90\% on ECQA.

\begin{takeaway}
\textbf{Takeaway:} Current best LoRA generation methods can reach task-specific SFT-level performance on seen tasks, with consistent improvements across unseen prompts.
\end{takeaway}

\subsection{Context-level LoRA Generation on Seen Datasets}
\label{work:context}
We evaluate context-level LoRA generation on the test splits of SQuAD, MuSiQue, and SQuAD-N using Generative Adapter on Mistral-7B and SHINE on Qwen3-8B.
In-Context retains the full context, while RAG uses the best retrieval depth among six tested settings ($k=5$ for both Mistral-7B and Qwen3-8B). Context Distillation (CD) performs per-context SFT on self-generated QA pairs. More discussion on the evaluation setup and the use of different base models is provided in Section~\ref{sec:imp_details} and Appendix~\ref{app:ga_qwen}. 

\begin{figure}[h!]
    \centering
    \includegraphics[width=0.9\linewidth]{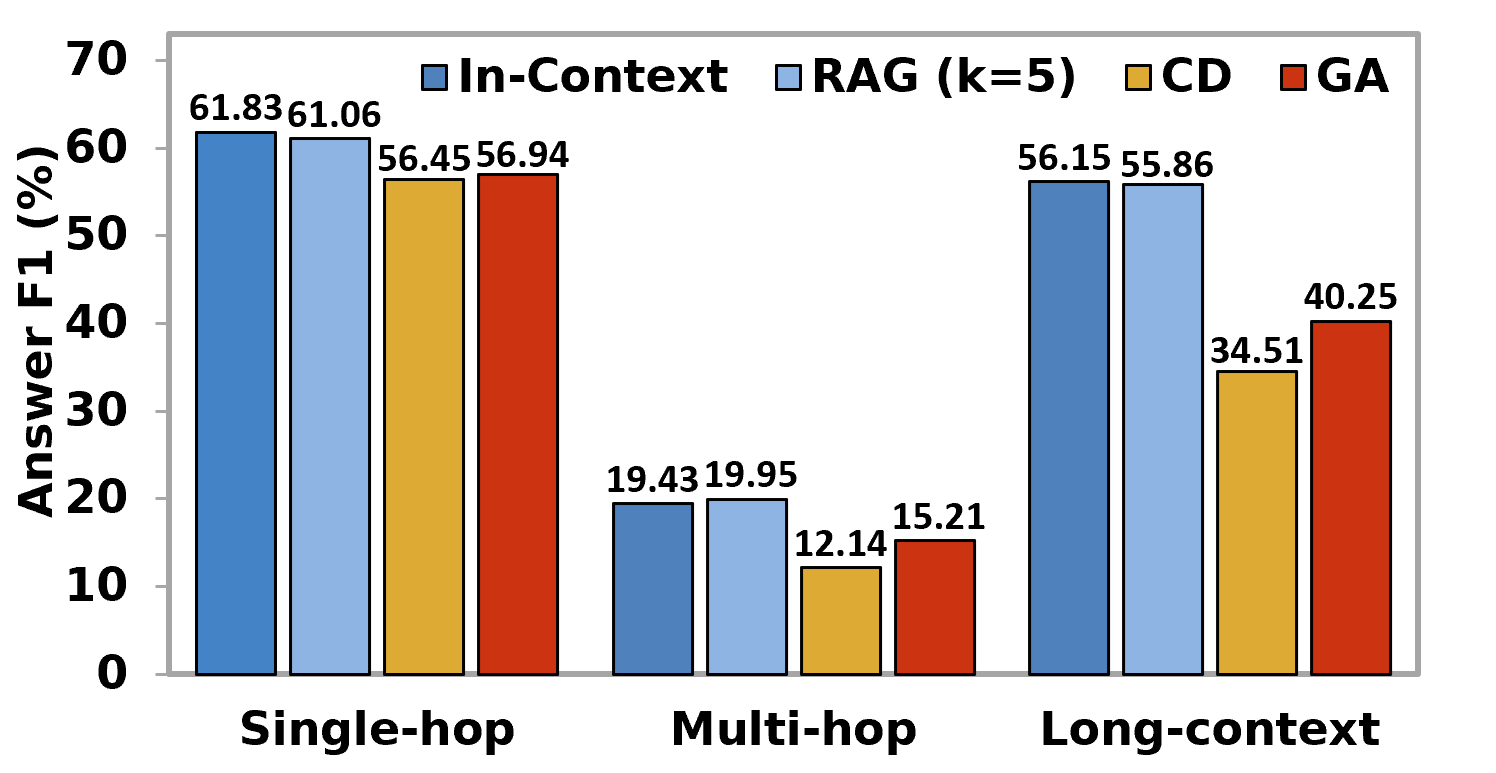}
    \caption{
    \textbf{Context-level LoRA generation with Generative Adapter on Mistral-7B.}
    GA directly generates LoRA adapters from input contexts, while CD trains per-context LoRA adapter using synthetic QA pairs generated from each context.
    %
    \emph{Generative Adapter improves over context distillation across all three settings without retaining the full context in the prompt or performing per-context SFT.}
    }
    \vspace{-2mm}
    \label{fig:context_ga}
\end{figure}

\noindent\textbf{Generative Adapter provides competitive context-level LoRA generation on Mistral-7B.}
Across the three QA settings, Generative Adapter matches or exceeds the performance of CD. On single-hop QA, Generative Adapter and CD perform similarly, with only a 0.49\% difference in F1. On multi-hop and long-context QA, Generative Adapter scores 3.07\% and 5.74\% higher than CD. This shows that Generative Adapter can achieve competitive context-specific performance without per-context SFT on Mistral-7B.

\begin{figure}[h!]
    \centering
    \includegraphics[width=0.9\linewidth]{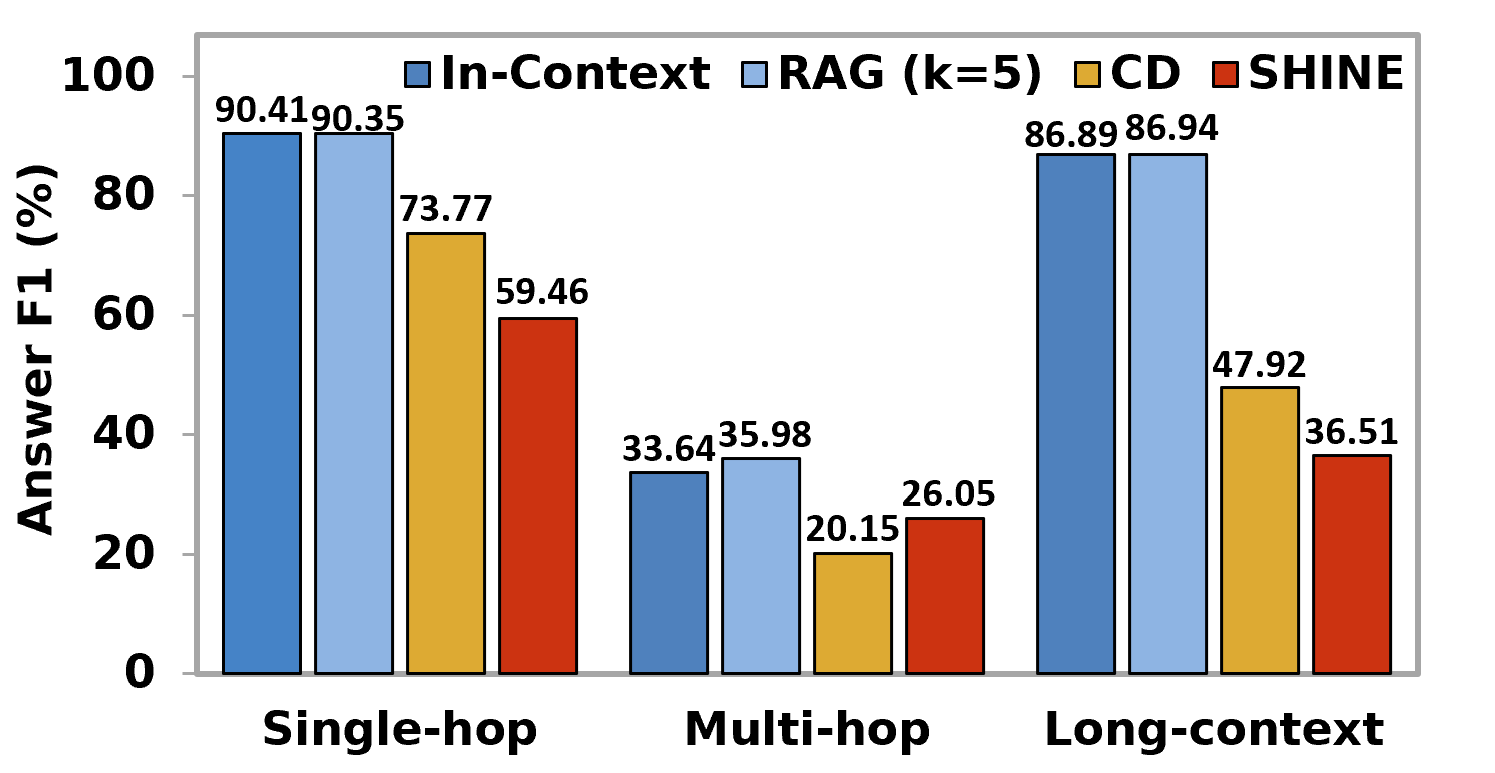}
    \caption{
    \textbf{Context-level LoRA generation with SHINE on Qwen3-8B.}
    \emph{SHINE generates context-specific LoRA adapters that support downstream QA without requiring access to the original context or additional per-context optimization.}}
    \vspace{-2mm}
    \label{fig:context_shine}
\end{figure}

\noindent\textbf{SHINE demonstrates basic feasibility on Qwen3-8B.} Across the three QA settings, SHINE demonstrates the ability to use generated LoRAs for context-specific question answering. Figure~\ref{fig:context_shine} reports F1 scores of 59.46\% on single-hop QA, 26.05\% on multi-hop QA, and 36.51\% on long-context QA. These results demonstrate that SHINE can support different types of context-dependent questions using generated adapters without per-context optimization.

Generative Adapter achieves performance comparable to or higher than per-context SFT on Mistral-7B, and SHINE demonstrates the ability to support downstream QA using generated LoRAs on Qwen3-8B. These results show that context-level LoRA generation can provide context-specific adaptation through generated parameters without retaining the original context during inference.

\begin{takeaway}
\textbf{Takeaway:} Context-level LoRA generation demonstrates the basic functionality in downstream QA, with performance comparable to CD in most of the settings.
\end{takeaway}

\subsection{Adaptation Efficiency}
\label{work:efficiency}

\begin{figure}[h!]
\centering
\includegraphics[width=\columnwidth]{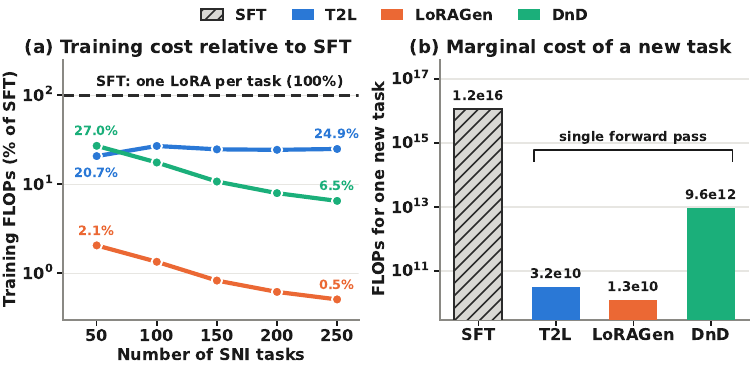}
\caption{
\textbf{Task-level adaptation efficiency.}
\textbf{(a)} Total training FLOPs as the number of SNI tasks increases, normalized by the cost of training one task-specific LoRA per task with SFT.
\textbf{(b)} Marginal FLOPs required to adapt to one new task after generator training, corresponding to a single forward pass for LoRA generation methods.
\emph{LoRA generation scales more efficiently across tasks and reduces the marginal cost of acquiring a new adapter.}
}
\vspace{-4mm}
\label{fig:efficiency_taskscale}
\end{figure}

\begin{figure*}[!t]
\centering
\includegraphics[width=0.88\textwidth]{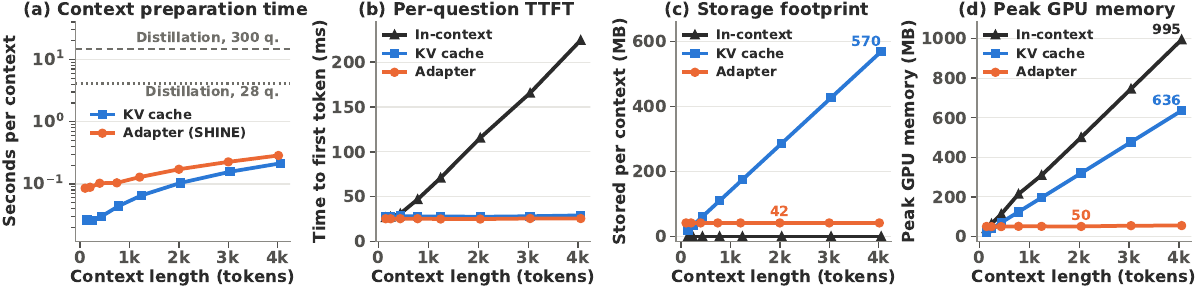}
\caption{
\textbf{Context-level adaptation efficiency with SHINE on Qwen3-8B.}
\textbf{(a)} One-time cost of preparing each context.
\textbf{(b)} Time to first token (TTFT) per question.
\textbf{(c)} Storage footprint per context.
\textbf{(d)} Peak GPU memory during inference.
\emph{Generated LoRAs provide low-cost context reuse while keeping storage and inference memory nearly constant as context length grows.}
}
\label{fig:context_efficiency}
\end{figure*}

LoRA generation provides a low-cost and efficient alternative for adaptation. At the task level, acquiring a new adaptation through SFT requires a separate optimization process, whereas a trained generator can produce the corresponding adapter through a single forward pass. At the context level, encoding context information into a generated LoRA can reduce inference overhead and storage costs. We study these two aspects in Figure~\ref{fig:efficiency_taskscale} and Figure~\ref{fig:context_efficiency}.

\noindent\textbf{LoRA generation reduces the cost of scaling and acquiring new task adaptations.}
As the number of tasks increases, the relative training cost of DnD and LoRAGen drops substantially compared with per-task SFT, while T2L stays at a relatively stable fraction of the SFT cost (Figure~\ref{fig:efficiency_taskscale}(a)). For example, DnD decreases from 20.7\% of the SFT cost at 50 tasks to 6.5\% at 250 tasks, and LoRAGen decreases from 2.1\% to 0.5\% over the same range.
As shown in Figure~\ref{fig:efficiency_taskscale}(b), LoRA generation can adapt to a new task in a single forward pass using roughly $10^3$--$10^6$ times less compute than task-specific SFT across the evaluated methods.

\vspace{-3mm}
\noindent\paragraph{Generated LoRAs reduce the cost of storing and reusing context.}
SHINE generates a context-specific adapter in under 0.3 seconds, compared with several seconds for context distillation (Figure~\ref{fig:context_efficiency}(a)). Once generated, the adapter provides per-question latency comparable to KV caching and avoids the growing cost of repeatedly processing the full context (Figure~\ref{fig:context_efficiency}(b)). The storage footprint of the adapter remains 42 MB as context length increases, whereas the KV cache grows to 570 MB at 4K tokens (Figure~\ref{fig:context_efficiency}(c)). The same pattern appears in inference memory, where the adapter uses about 50 MB at 4K tokens compared with 636 MB for the KV cache and 995 MB for full in-context inference (Figure~\ref{fig:context_efficiency}(d)). A similar trend is observed with Generative Adapter on Mistral-7B, with results provided in Appendix~\ref{app:context_efficiency_ga}.

\begin{takeaway}
\textbf{Takeaway:} LoRA generation reduces adaptation cost by producing task- or context-specific parameters that can be directly used at inference time without further optimization.
\end{takeaway}

\vspace{-2mm}

\section{What Comes Next}

\label{sec:next}

\subsection{Generalization to Unseen Tasks}
\label{next:generalization}
We study how well existing LoRA generators generalize to unseen tasks and explore potential directions for improving generalization. Given the importance of training-data scale for generalization, we follow the task selection of T2L~\citep{t2l} and train generators on 220 SNI~\citep{sni} tasks. We first evaluate their performance on unseen tasks and identify limitations in generalization. We then investigate whether increasing training-task density offers a viable path toward better generalization.

\begin{table*}[t]
\centering
\small
\setlength{\tabcolsep}{4pt}
\renewcommand{\arraystretch}{1.1}
\resizebox{\textwidth}{!}{
\begin{tabular}{l cc ccccccccccc}
\toprule
\multirow{3}{*}{\textbf{Method}}
& \multicolumn{2}{c}{\textbf{SNI (Avg.)}}
& \multicolumn{11}{c}{\textbf{Unseen-Task Generalization}} \\
\cmidrule(lr){2-3} \cmidrule(lr){4-14}
& Seen & Unseen & ARC-C & ARC-E & BoolQ & GSM8K & HellaSwag & HumanEval & MBPP & OBQA & PIQA & WinoGrande & \multirow{2}{*}{\textbf{Avg.}} \\
& \textit{(220 tasks)} & \textit{(36 tasks)} & \textit{Acc. (\%)} & \textit{Acc. (\%)} & \textit{Acc. (\%)} & \textit{Acc. (\%)} & \textit{Acc. (\%)} & \textit{Pass@1 (\%)} & \textit{Pass@1 (\%)} & \textit{Acc. (\%)} & \textit{Acc. (\%)} & \textit{Acc. (\%)} & \\
\midrule
Base
& 22.36 & 24.29 & 62.63 & 71.42 & 33.79 & 63.46 & 30.05 & 50.00 & 68.25 & 40.60 & 53.21 & 34.65 & 50.81 \\
SFT
& 83.80 & 77.72 & 81.57 & 90.91 & 79.45 & 79.27 & 83.17 & 51.22 & 50.26 & 82.20 & 77.31 & 49.57 & 72.49 \\
ICL (5-shot)
& 59.86{\tiny$\pm$0.53} & \textbf{54.65}{\tiny$\pm$1.11} & \underline{78.75}{\tiny$\pm$0.47} & \underline{91.22}{\tiny$\pm$0.12} & \underline{73.09}{\tiny$\pm$3.96} & \textbf{22.98}{\tiny$\pm$2.94} & \underline{43.75}{\tiny$\pm$1.62} & \textbf{52.13}{\tiny$\pm$6.88} & 58.89{\tiny$\pm$18.17} & \underline{72.42}{\tiny$\pm$0.96} & \textbf{69.13}{\tiny$\pm$4.40} & \underline{50.30}{\tiny$\pm$0.40} & \textbf{61.27} \\
DnD
& 51.21{\tiny$\pm$0.04} & 49.92{\tiny$\pm$0.19} & 76.71{\tiny$\pm$0.10} & 89.55{\tiny$\pm$0.11} & 44.56{\tiny$\pm$0.16} & 3.00{\tiny$\pm$0.20} & 28.21{\tiny$\pm$0.15} & \underline{51.71}{\tiny$\pm$0.80} & \textbf{70.42}{\tiny$\pm$0.57} & 64.96{\tiny$\pm$0.09} & 57.25{\tiny$\pm$0.15} & 49.58{\tiny$\pm$0.35} & 53.59 \\
T2L
& \underline{65.55}{\tiny$\pm$0.06} & \underline{54.10}{\tiny$\pm$0.47} & 66.75{\tiny$\pm$4.88} & 83.87{\tiny$\pm$4.19} & 52.67{\tiny$\pm$4.10} & 7.20{\tiny$\pm$3.69} & 0.29{\tiny$\pm$0.27} & 34.35{\tiny$\pm$5.19} & \underline{68.34}{\tiny$\pm$0.93} & 59.07{\tiny$\pm$4.23} & 42.17{\tiny$\pm$11.64} & \textbf{50.80}{\tiny$\pm$1.39} & 46.55 \\
LoRAGen
& \textbf{69.40}{\tiny$\pm$0.07} & 42.20{\tiny$\pm$0.57} & \textbf{79.38}{\tiny$\pm$0.30} & \textbf{92.69}{\tiny$\pm$0.15} & \textbf{80.86}{\tiny$\pm$0.22} & \underline{9.12}{\tiny$\pm$0.04} & \textbf{67.26}{\tiny$\pm$0.17} & 42.28{\tiny$\pm$1.53} & 58.55{\tiny$\pm$0.15} & \textbf{74.47}{\tiny$\pm$1.29} & \underline{61.92}{\tiny$\pm$1.01} & 38.75{\tiny$\pm$4.52} & \underline{60.53} \\
\bottomrule
\end{tabular}
}
\caption{
\textbf{Generalization to unseen tasks.}
Generators are trained on 220 SNI tasks and evaluated on 36 unseen SNI tasks and 10 additional unseen benchmarks. SNI is evaluated using exact match, and the ten benchmarks use accuracy or pass@1. The average is computed over the ten unseen benchmarks. Among ICL and generation methods, bold and underline indicate the best and second-best results, respectively.
\emph{LoRA generators show limited and inconsistent generalization beyond their training tasks.}
}
\vspace{-4mm}

\label{tab:t2l_setting}
\end{table*}

\noindent\textbf{Generalization remains limited on unseen tasks.}
To support better generalization, we increase the number of training tasks to 220 using SNI, covering diverse categories such as sentiment analysis, commonsense classification, and text matching. We also enforce a consistent output format across tasks to reduce confounding factors when assessing generalization. We first evaluate the generators on 36 held-out SNI tasks. 
Table~\ref{tab:t2l_setting} shows that generated LoRAs outperform the base model on the 36 held-out SNI tasks, but remain below task-specific SFT. We evaluate ten unseen benchmarks covering task types similar to those in SNI. Generated LoRAs improve over the base model on several benchmarks, including ARC-E and BoolQ, but perform worse on others, such as GSM8K and HellaSwag.

These results suggest that generalization in LoRA generation depends on the relationship between training and unseen tasks. Generated LoRAs may transfer learned adaptation patterns to tasks with similar requirements, but struggle when the training tasks provide insufficient coverage of the target task space. This motivates investigating training-task density as a factor in LoRA generation generalization.

\begin{figure}[h!]
\centering
\vspace{-3mm}
\includegraphics[width=\columnwidth]{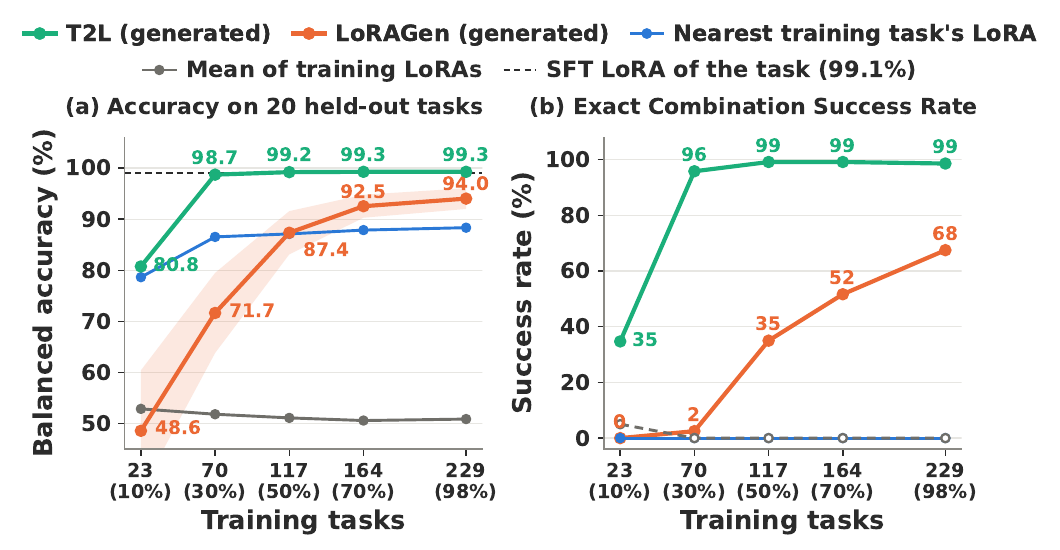}
\caption{
\textbf{Effect of training-task density on generalization.}
Generators are trained on increasing numbers of tasks defined by combinations of eight DBpedia classes and evaluated on 20 unseen tasks.
\textbf{(a)} Balanced accuracy on unseen tasks, with task-specific SFT as a reference.
\textbf{(b)} Percentage of generated adapters that correctly implement eight class decisions.
\emph{Increasing training-task coverage improves generalization to unseen task combinations for both T2L and LoRAGen. T2L with downstream loss requires fewer training tasks than LoRAGen with weight-space supervision.}
}
\vspace{-1mm}
\label{fig:density_curve}
\end{figure}

\vspace{-2mm}
\noindent\textbf{Training-task density improves generalization.}
We define training-task density as the proportion of tasks covered within a structured task space. Using eight DBpedia classes, we construct tasks based on different subsets of classes and gradually increase the number of training tasks, keeping 20 tasks unseen for evaluation. Figure~\ref{fig:density_curve} shows that both T2L and LoRAGen improve as training-task density increases. At 70 training tasks, T2L reaches 98.7\% balanced accuracy and 96\% exact combination success, compared with 71.7\% balanced accuracy and only 2\% exact combination success for LoRAGen. With 229 training tasks, LoRAGen improves to 94.0\% balanced accuracy and 68\% exact combination success. 
In contrast, both the nearest training LoRA and the mean of training LoRAs show limited balanced accuracy in Figure~\ref{fig:density_curve}(a) and achieve 0\% exact combination success in Figure~\ref{fig:density_curve}(b). This shows that generated LoRAs can generalize to unseen task combinations beyond simply reusing existing training adapters.
On the other hand, T2L with downstream loss (Eq.~\ref{eq:task}) generalizes with fewer training tasks than LoRAGen with weight-space supervision (Eq.~\ref{eq:weight}). 


\begin{takeaway}
\textbf{Takeaway:} Training on diverse task combinations improves generalization to unseen tasks.
\end{takeaway}

\subsection{Task-Condition Following in LoRA Generation}
\label{sec:evalcha}

Existing LoRA generation methods are primarily evaluated by their downstream task performance. However, achieving good task performance does not necessarily mean that the generated adapter follows its conditioning task. We therefore study task-condition following through matched and mismatched conditioning inputs and cross-task performance comparisons.

\begin{figure}[h!]
\centering
\includegraphics[width=0.85\columnwidth]{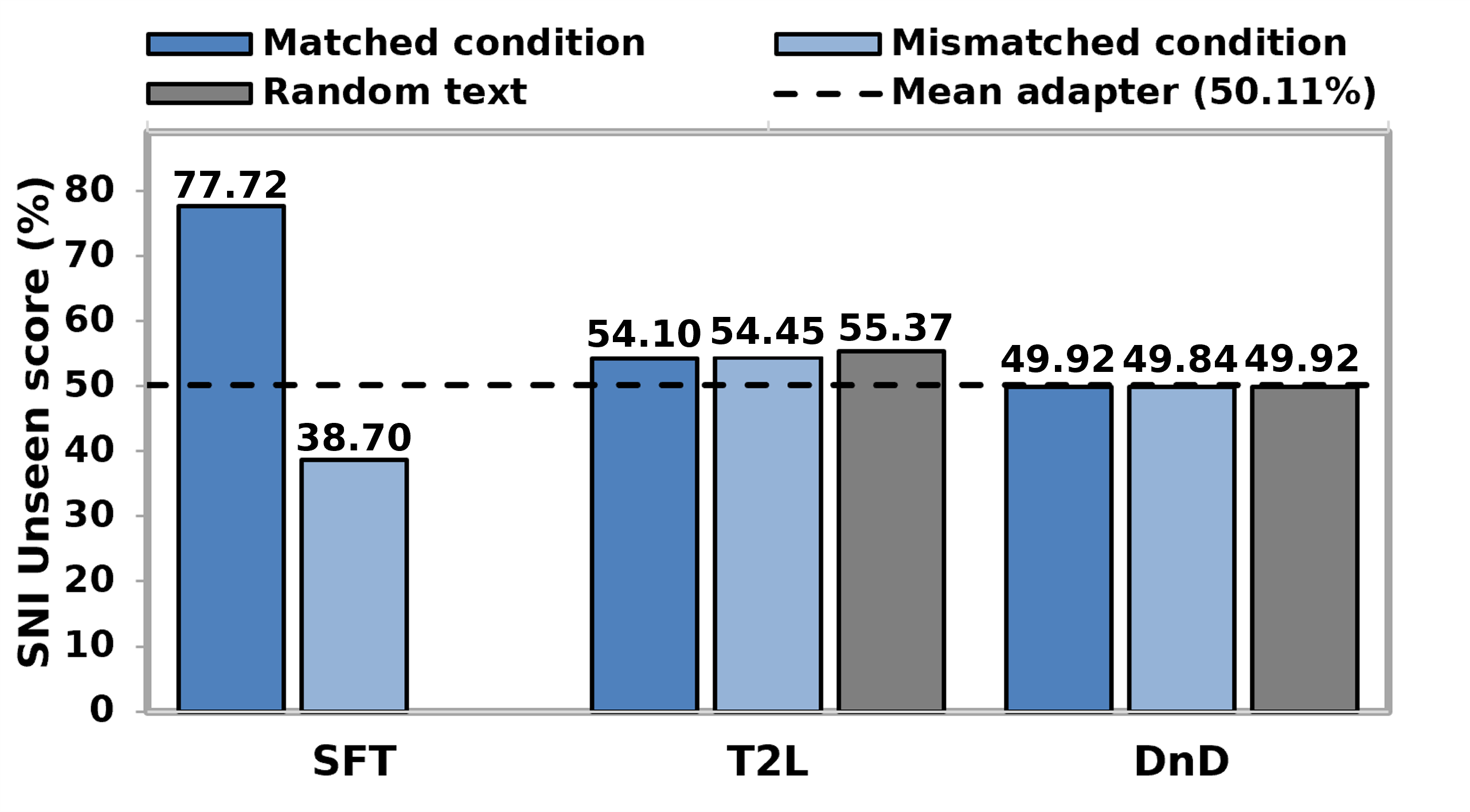}
\vspace{-3mm}
\caption{
\textbf{Effect of conditioning inputs on unseen-task performance.}
Performance on 36 unseen SNI tasks under matched task descriptions (the target task description), mismatched task descriptions (a description of another task), and random text. The dashed line indicates the performance of the mean adapter obtained by averaging 220 task-specific LoRA adapters from the training set.
\emph{Downstream performance alone is insufficient to assess the quality of LoRA generation.}
}
\vspace{-3mm}
\label{fig:condition_following}
\end{figure}

\noindent\textbf{Downstream performance does not fully reflect how well generated LoRAs follow their task conditions.}
Figure~\ref{fig:condition_following} compares performance on unseen tasks under matched conditioning, mismatched conditioning, and random text.

SFT performance drops from 77.72\% to 38.70\% when evaluating an adapter trained for another task.
In contrast, T2L scores 54.10\% with the matched condition, 54.45\% with the mismatched condition, and 55.37\% with random text.
Similarly, DnD scores 49.92\%, 49.84\%, and 49.92\% under the three conditions. These scores are close to the 50.11\% of the mean adapter, obtained by averaging the weights of the 220 task-specific SFT adapters from the training set.
These results show that T2L and DnD achieve reasonable improvements over the base model (Table~\ref{tab:t2l_setting}), but these gains do not necessarily indicate that generated LoRAs follow their task conditions.

\begin{figure}[h!]
\centering
\includegraphics[width=\columnwidth]{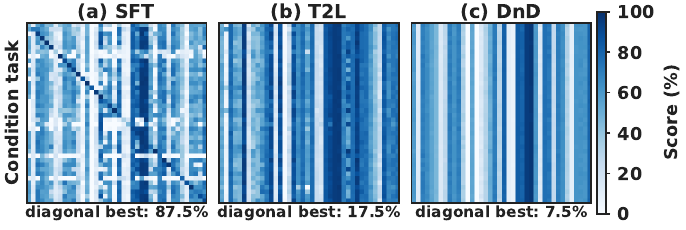}
\caption{\textbf{Cross-task evaluation of task-specific adaptation on 40 seen SNI tasks.} Each row represents an adapter trained or generated for a conditioning task, and each column represents an evaluation task. Cell colors indicate downstream task scores (\%). The percentage below each panel indicates how often the matched adapter achieves the highest score among all 40 adapters.
\emph{Generated LoRAs do not consistently achieve the highest performance on their conditioning tasks.}
}
\vspace{-6mm}

\label{fig:cross_task_seen}
\end{figure}

\noindent\textbf{Generated LoRAs do not consistently achieve the highest performance on their corresponding tasks.}
Figure~\ref{fig:cross_task_seen} compares adapters trained or generated for 40 seen SNI tasks across all evaluation tasks. The matched SFT adapter achieves the highest score on 87.5\% of tasks, compared with 17.5\% for T2L and 7.5\% for DnD. These results suggest that generated LoRAs do not consistently show the strongest performance on the tasks specified by their conditioning prompts.

We observe that different conditioning inputs have limited influence on the downstream performance of T2L and DnD, and that their generated adapters do not consistently perform best on the tasks specified by their prompts. These findings suggest that task-condition following should be considered alongside downstream task performance when evaluating LoRA generation.

\begin{takeaway}
\textbf{Takeaway:} Task-condition following should be taken into consideration when we evaluate LoRA generation.
\end{takeaway}

Additional experimental details, results, and discussion are provided in Appendices~\ref{app:setup} to~\ref{sec:terminology}.


\section{Conclusion}
\label{sec:conclusion}
In this paper, we present a systematic empirical analysis of LoRA generation across task-level and context-level adaptation. 
Our experiments show that task-level LoRA generation approaches task-specific SFT performance on seen tasks at substantially lower adaptation costs, and context-level generation achieves performance comparable to context distillation in most settings, with lower context storage costs and test-time memory usage.
We identify limited generalization to unseen tasks and find that more diverse task compositions during training are associated with better generalization. We also show that task-condition following should be considered when evaluating LoRA generation.
Based on the findings, We suggest that future research should focus on (1) improving generalization to unseen tasks to achieve performance comparable to task-specific SFT, and (2) considering additional evaluation dimensions beyond downstream task performance, such as task-condition following, when assessing LoRA generation methods.
%
\clearpage
\newpage
\section{Limitations}
\label{sec:limitations}

Although we evaluate LoRA generation on adaptation performance, efficiency, generalization to unseen tasks, and task-condition following, several questions remain open.
First, a robustness analysis under noisy or poisoned condition 
inputs remains to be done. All our experiments use clean task 
descriptions and clean contexts, but noisy or poisoned inputs may 
affect both generator training and the quality of adapters at 
inference time.
Second, a controlled analysis is needed to test whether current training paradigms encourage shortcut learning in LoRA generation. Current objectives, including parameter reconstruction, weight-space supervision, and downstream loss, can lead generators to memorize training adapters.
Finally, a scaling analysis of generator training data is needed. 
Studying how generation quality changes as the generator sees more 
tasks, more domains, or more training tokens would help establish 
scaling laws for LoRA generation and clarify whether current 
generalizability limits are inherent or can be closed by data scale.
\bibliography{custom}
\appendix
\section{Experimental Setup}
\label{app:setup}

\subsection{Dataset and Base Model}
\label{app:dataset_model}
We evaluate five LoRA generation methods, three for task-level adaptation and two for context-level adaptation.

\noindent\paragraph{Datasets.} For task-level evaluation on 20 seen tasks, we use three mathematical reasoning benchmarks (GSM8K~\citep{gsm8k}, MATH~\citep{math}, and MathQA~\citep{amini2019mathqa}), five commonsense benchmarks (ART~\citep{Bhagavatula2020Abductive}, PIQA~\citep{piqa}, ECQA~\citep{ecqa}, e-SNLI~\citep{esnli}, and CommonGen~\citep{lin2020commongen}), and 12 code generation subsets from KodCode~\citep{xu2025kodcode} (Algorithm, APPS, Code Contests, Codeforces, Data Structure, Docs, Evol, Filter, LeetCode, Package, Prefill, and TACO).
For generalization analysis, we use Super-Natural Instructions (SNI)~\citep{sni}, with 220 training tasks and 36 unseen evaluation tasks, along with 10 external benchmarks. We also construct structured classification tasks from DBpedia~\citep{dbpedia-class} using combinations of eight categories to study the relationship between training-task density and generalization.
For context-level evaluation, we use SQuAD~\citep{squad}, MuSiQue~\citep{trivedi2022musique}, and SQuAD-N.

\noindent\paragraph{LoRA Configuration.}
For task-level experiments, we use rank-16 LoRA with $\alpha=32$ across seven linear modules for both the 20 seen tasks and SNI, and rank-8 LoRA with $\alpha=16$ on MLP projections for DBpedia. For context-level experiments, we follow the configurations of the released checkpoints for Generative Adapter~\citep{genadapter} and SHINE~\citep{shine}. Specifically, Generative Adapter uses rank-128 LoRA on attention output projections across 32 layers, while SHINE uses rank-8 LoRA across seven linear modules in all 36 layers.

\paragraph{DnD~\citep{dnd}.} 
We retrain DnD on Qwen3-1.7B-Base~\citep{qwen3} using the original parameter reconstruction objective. We train the generator using AdamW with a batch size of 16 and a learning rate of $3\times10^{-5}$ for 10 epochs. We evaluate the generator every 100 steps using 10 held-out batches per seen task or 24 validation tasks for SNI, and select the checkpoint with the lowest validation reconstruction loss.

\paragraph{T2L~\citep{t2l}.}
We retrain T2L on Qwen3-1.7B-Base~\citep{qwen3} using the original supervised fine-tuning objective, in which the loss of the generated adapter on the task data is backpropagated to the generator. We train the generator using AdamW with a batch size of 8 and a learning rate of $1\times10^{-4}$, reduced to $3\times10^{-5}$ on SNI for stability.

\paragraph{LoRAGen~\citep{huang2026loragen}.}
We retrain LoRAGen on Qwen3-1.7B-Base~\citep{qwen3} using the original two-stage objective: a variational autoencoder is first trained to reconstruct LoRAs, and a latent diffusion model is then trained to generate its latents from the task description. We train both using Adam, the autoencoder with a batch size of 8 and a learning rate of $1.5\times10^{-3}$ for up to 30 epochs, and the denoiser with a batch size of 64 and a learning rate of $3\times10^{-4}$.

\paragraph{SHINE~\citep{shine}.}
SHINE encodes input contexts into LoRA adapters through a hypernetwork with cross-layer information exchange. We use the released SHINE checkpoint with Qwen3-8B~\citep{qwen3} as the base model. We evaluate its question-answering performance on SQuAD, MuSiQue, and SQuAD-N (Figure~\ref{fig:context_shine}), and measure FLOPs, time to first token (TTFT), storage footprint, and peak GPU memory in the efficiency analysis (Figure~\ref{fig:context_efficiency}).

\paragraph{Generative Adapter~\citep{genadapter}.}
Generative Adapter compresses input contexts into LoRA weights through end-to-end training. We use the released checkpoint with Mistral-7B-Instruct~\citep{mistral7b} as the base model. We evaluate its question-answering performance on SQuAD, MuSiQue, and SQuAD-N (Figure~\ref{fig:context_ga}), and measure FLOPs, time to first token (TTFT), storage footprint, and peak GPU memory in the efficiency analysis (Figure~\ref{fig:context_efficiency_ga}).

\subsection{Task Descriptions}
\label{sec:task_desc}

\subsubsection{Examples of SNI Tasks}
\label{sec:sni_task_examples}

We provide five examples of SNI tasks used in our task-level experiments.

\paragraph{String Concatenation.}
Given a list of strings, concatenate them in order into a single string.

\begin{quote}\small\ttfamily
Input: ['a', 'Y', 'though', 'H', 'b']\\
Answer: aYthoughHb
\end{quote}

\paragraph{SNLI.}
Given two sentences, decide whether the second is entailed by, contradicts, or is neutral with respect to the first.

\begin{quote}\small\ttfamily
Sentence 1: A punk rocker screaming on stage at concert.\\
Sentence 2: The punk rocker whispers the lyrics to his song.\\
Answer: C
\end{quote}

\paragraph{Text-to-SQL.}
Translate a natural language question into an executable SQL query.

\begin{quote}\small\ttfamily
Question: What are the titles of all albums that start with A in alphabetical order?\\
Answer: SELECT title FROM albums WHERE title LIKE 'A\%' ORDER BY title
\end{quote}

\paragraph{Yes/No.}
Given a passage and a yes-or-no question about it, answer based on the information in the passage.

\begin{quote}\small\ttfamily
Passage: The Republic of Albania has been an official candidate for accession to the European Union (EU) since June 2014 and is on the current agenda for future enlargement of the EU.\\
Question: is albania a member of the european union?\\
Answer: No
\end{quote}

\paragraph{OpenPI.}
Given an entity, an attribute, and its states before and after a change, describe the change in a single sentence.

\begin{quote}\small\ttfamily
Entity: you | Before: planning | After: now hunting for rocks | Attr: focus\\
Answer: focus of you was planning before and now hunting for rocks afterwards
\end{quote}

\subsection{Evaluation Metrics}
\label{sec:metrics}

We use standard metrics for each task category.

\paragraph{Task-Level Evaluation on Seen Tasks.}
We report accuracy for GSM8K, MATH, MathQA, ART, PIQA, ECQA, and e-SNLI, ROUGE-L for CommonGen, and Pass@1 for KodCode.

\paragraph{SNI Tasks.}
We report exact match (EM) accuracy for the 280 selected SNI tasks, including 220 training tasks, 24 validation tasks, and 36 unseen tasks. Predictions are normalized by lowercasing and removing punctuation and extra whitespace before comparison with reference answers. We report the average EM accuracy across tasks.

\paragraph{Context-Level QA.}
We report token-level F1 for SQuAD, MuSiQue, and SQuAD-N, measuring the overlap between predicted and reference answers.

\paragraph{Efficiency.}
For task-level adaptation, we report GPU hours and FLOPs for training, and the FLOPs required to generate a new adapter. For context-level adaptation, we report context preparation time and FLOPs, per-question inference FLOPs, and storage footprint. We additionally measure time to first token (TTFT) and peak GPU memory across context lengths. We compare LoRA generation with task-specific SFT, context distillation, and inference baselines (in-context prompting, KV caching, and RAG). We count two FLOPs per multiply-accumulate operation. All experiments use a single node with 4 NVIDIA H100 NVL GPUs (96 GB per GPU).

\subsection{Implementation Details}
\label{sec:imp_details}

All results reported in this paper are produced by us without using an external evaluation harness. For task-level methods, we train the generators under a unified experimental setup. For context-level methods, we use the officially released checkpoints and implementations. We implement the evaluation pipeline, including data processing, inference, and metric computation.

\paragraph{Task-Level LoRA Generation.}
We train T2L, DnD, and LoRAGen using Qwen3-1.7B-Base~\citep{qwen3} as the frozen base model. All three methods are evaluated under the same task splits and evaluation protocol. T2L and LoRAGen generate adapters conditioned on task descriptions, whereas DnD uses task-specific data samples. We compare generated adapters with task-specific SFT, the unadapted base model, and 5-shot ICL. The evaluation covers 20 seen tasks across mathematics, commonsense reasoning, and code generation (Table~\ref{tab:task_level_seen}).

\paragraph{Context-Level LoRA Generation.}
We evaluate Generative Adapter~\citep{genadapter} using its released checkpoint with Mistral-7B-Instruct~\citep{mistral7b}, and SHINE~\citep{shine} using its released checkpoint with Qwen3-8B~\citep{qwen3}. Both methods are evaluated on SQuAD, MuSiQue, and SQuAD-N. We compare each method against baselines using the same base model, including In-Context inference, RAG, and context distillation. The input context is encoded into a LoRA adapter, and the original context is excluded from the prompt when evaluating generated adapters (Figures~\ref{fig:context_ga} and~\ref{fig:context_shine}).

\paragraph{Context Distillation.}
Context distillation (CD) trains a separate LoRA adapter for each context using synthetic question-answer pairs generated by Qwen3-8B~\citep{qwen3}. We use 300 synthetic QA pairs per context. During training, the model receives the context together with each question and learns to produce the corresponding answer. At evaluation time, the context is removed from the prompt. We evaluate CD separately with Mistral-7B-Instruct and Qwen3-8B.

\paragraph{Retrieval-Augmented Generation (RAG).}
We split each context at sentence boundaries into chunks of 150--200 tokens, with approximately 30 tokens of overlap. Contexts shorter than one chunk are kept intact. For each question, we retrieve passages from its corresponding context using \texttt{bge-large-en-v1.5}, selecting the top 20 chunks by cosine similarity and reranking them with \texttt{bge-reranker-large}. We evaluate six retrieval depths ($k \in \{1,2,3,5,10,20\}$) and select $k=5$ based on validation QA performance for both Mistral-7B-Instruct and Qwen3-8B. The top-$k$ reranked chunks are included in the prompt with the question. All comparisons use the same base model and evaluation questions.

\paragraph{In-Context Learning.}
For task-level evaluation, we use 5-shot ICL with demonstrations sampled from the corresponding task. For context-level evaluation, In-Context inference includes the original context in the prompt when answering each question.

\paragraph{Unseen-Task Generalization.}
We select 280 tasks from Super-NaturalInstructions (SNI)~\citep{sni}, divided into 220 training tasks, 24 validation tasks, and 36 unseen tasks. The generators are trained on the 220 training tasks and evaluated on the 36 held-out tasks.

\paragraph{Training-Task Density.}
We construct a structured task space using eight DBpedia classes. Each task is defined by a subset of classes, and we vary the number of training tasks while holding out 20 task combinations for evaluation. We evaluate T2L and LoRAGen using balanced accuracy and exact combination success. We also compare against the nearest training LoRA and the mean of the training adapters to examine whether generated adapters generalize beyond reusing existing training solutions (Figure~\ref{fig:density_curve}).

\paragraph{Task-Condition Following.}
We evaluate sensitivity to conditioning inputs on 36 unseen SNI tasks. For each target task, we generate adapters using its own task description, a description from another task, or random text. We compare downstream performance under these conditions and include the mean adapter obtained by averaging the 220 training adapters as a reference (Figure~\ref{fig:condition_following}). 
We further evaluate task-condition following using 40 seen SNI tasks. Each adapter is evaluated on all 40 tasks, producing a cross-task performance matrix. We compare task-specific SFT adapters with adapters generated by T2L and DnD. For each evaluation task, we measure whether the adapter trained or generated for that task achieves the highest performance among the 40 adapters (Figure~\ref{fig:cross_task_seen}).

\paragraph{Task-Level Efficiency.}
We measure the total training cost of task-specific SFT, T2L, DnD, and LoRAGen as the number of tasks increases. We report GPU hours and FLOPs, including generator training costs. For generation methods, this corresponds to generating an adapter from a new condition, whereas task-specific SFT requires a separate optimization process (Figure~\ref{fig:efficiency_taskscale}).

\paragraph{Context-Level Efficiency.}
We evaluate the cost of preparing and reusing contexts through generated LoRA adapters, context distillation, In-Context inference, RAG, and KV caching. We measure context preparation time and FLOPs, per-question inference FLOPs, and storage footprint. We additionally measure time to first token (TTFT) and peak GPU memory across different context lengths. The main analysis uses SHINE on Qwen3-8B, with corresponding results for Generative Adapter on Mistral-7B reported in Appendix~\ref{app:context_efficiency_ga} (Figure~\ref{fig:context_efficiency}).

\paragraph{Decoding.}
We use greedy decoding for model evaluation.

\section{Methods Compared}
\label{sec:methods_compared}

Table~\ref{tab:method_comparison} characterizes the five analyzed methods along four dimensions: the conditioning input, the generator architecture, the granularity at which weights are produced, and the supervision used to train the generator.

\begin{table}[h!]
\centering
\small
\setlength{\tabcolsep}{4pt}
\resizebox{\columnwidth}{!}{%
\begin{tabular}{@{}lcccc@{}}
\toprule
\textbf{Method} & \textbf{Condition} & \textbf{Generator} & \textbf{Granularity} & \textbf{Supervision} \\
\midrule
T2L & Task Description & Hypernetwork & Layer-wise & Reconstruction / SFT \\
DnD & Data Samples & Hypernetwork & Full model & Weight reconstruction \\
LoRAGen & Task Description & Latent Diffusion & Full model & Weight-space supervision \\
Gen Adapter & Context & Fast-weight & Layer-wise & Pretraining + IFT \\
SHINE & Context & Hypernetwork & Layer-wise & Pretraining + IFT \\
\bottomrule
\end{tabular}%
}
\caption{\textbf{Design dimensions of the five analyzed LoRA generation methods.}}
\label{tab:method_comparison}
\end{table}

\paragraph{T2L.}
T2L embeds the task description with a pretrained text encoder, concatenates it with learnable embeddings for the layer index and module type (e.g., query and value projections), and feeds the result to an MLP hypernetwork that outputs the LoRA $A$ and $B$ matrices. It can be trained by reconstructing pre-collected task-specific LoRAs or end-to-end with an SFT loss.

\paragraph{DnD.}
DnD takes a batch of data samples from the target dataset as the condition. A frozen text encoder embeds the samples, and a convolutional decoder progressively upsamples the embedding to the LoRA weights of all layers in one pass. It is trained to reconstruct pre-collected task-specific LoRA checkpoints from their corresponding samples.

\paragraph{LoRAGen.}
LoRAGen generates task-specific LoRA adapters from natural language descriptions using a latent diffusion model. It first trains an autoencoder to map LoRA parameters into a compact latent space, using weight-space supervision to match the direction and singular values of the full weight updates. A diffusion model then learns to generate these latent representations conditioned on task descriptions.

\paragraph{Generative Adapter.}
Generative Adapter feeds the context through the frozen base LM and uses each layer's own hidden states as the condition. A lightweight generator at each layer linearly maps these hidden states to a low-rank weight update for that layer, so all updates are produced layer-independently in a single forward pass. It is first pretrained with two self-supervised tasks, reconstructing the input context and completing subsequent tokens from the generated weights, and then fine-tuned on pairs of context and instruction, where the generator produces weights from the context and the adapted model is supervised to answer the instruction correctly.

\paragraph{SHINE.}
SHINE appends a set of learnable memory tokens to the context and feeds both through the frozen base LM. The hidden states of these memory tokens at each layer form that layer's memory state, reusing the LLM itself as the context encoder. A lightweight Transformer then exchanges information across the per-layer memory states and generates the LoRA for each layer, so the layers are generated jointly rather than independently. Like Generative Adapter, it is first pretrained to reconstruct the input context and complete subsequent tokens from the generated weights, then fine-tuned on pairs of context and instruction.

\begin{table}[h!]
\centering
\small
\resizebox{\columnwidth}{!}{%
\begin{tabular}{@{}lll@{}}
\toprule
\textbf{Method} & \textbf{Pros} & \textbf{Cons} \\
\midrule
T2L & Language-conditioned; lightweight & Architecture-specific \\
DnD & Sample-based conditioning & Large output space \\
LoRAGen & Weight-space supervision & Multi-stage training \\
Gen Adapter & Lightweight layer-wise generation & No cross-layer communication \\
SHINE & Cross-layer information exchange & Higher generation overhead \\
\bottomrule
\end{tabular}%
}
\caption{\textbf{Architectural trade-offs of the five analyzed LoRA generation methods.}}
\label{tab:method_tradeoff}
\end{table}

\paragraph{Trade-offs.}
Table~\ref{tab:method_tradeoff} summarizes the practical trade-offs. Generative Adapter is the cheapest to run, but its layers never communicate and its module coverage is limited. SHINE reaches the strongest adaptation quality, at the cost of higher latency and compute. T2L scales across model sizes and is the only method conditioned on natural language, but its hypernetwork is tied to one architecture. DnD receives a richer task signal, but its generator must be retrained for each base model. LoRAGen uses weight-space supervision to address the ambiguity of LoRA factorization, but requires multi-stage training. For context-level adaptation, Generative Adapter fits limited compute while SHINE fits quality-first settings. For task-level adaptation, T2L is preferable when the same architecture comes in different sizes.

\section{Additional Experimental Results}
\label{sec:add_results}

This section provides additional experimental results supporting the main paper. Appendix~\ref{sec:add_baselines} evaluates prompt tuning as an additional context-level baseline. Appendix~\ref{sec:hint_controlled} examines the effect of task hints using the released T2L checkpoint. Appendix~\ref{app:tlseenkod} reports detailed results on the 12 KodCode subsets. Appendix~\ref{app:ga_qwen} describes our attempt to train Generative Adapter on Qwen3-8B. Appendix~\ref{app:context_efficiency_ga} provides additional efficiency results for Generative Adapter. Appendix~\ref{app:larger_models} evaluates a larger base model and a different model family. Appendix~\ref{app:context_same_backbone} compares context-level methods on the same backbone. Appendix~\ref{app:sni_scaling} scales the number of SNI training tasks. Appendix~\ref{app:param_similarity} analyzes the parameter-space similarity of generated adapters. Appendix~\ref{app:density_14} extends the density study to 14 DBpedia classes. Appendix~\ref{app:total_cost} compares the training and generation cost of LoRA generators with per-task SFT.

\begin{table}[h!]
\centering
\small
\setlength{\tabcolsep}{4pt}
\begin{tabular*}{\columnwidth}{@{\extracolsep{\fill}}c l c c c}
\toprule
& \textbf{Method}
& \textbf{Single-hop}
& \textbf{Multi-hop}
& \textbf{SQuAD-N} \\
\midrule
\multirow{5}{*}{\rotatebox[origin=c]{90}{\textbf{Mistral-7B}}}
  & In-Context & \textbf{61.83} & 19.43 & \textbf{56.15} \\
  & RAG ($k=5$) & 61.06 & \textbf{19.95} & 55.86 \\
  & CD & 56.45 & 12.14 & 34.51 \\
  & Prompt Tuning & 13.19 & 7.42 & 13.22 \\
  & Gen Adapter & 56.94 & 15.21 & 40.25 \\
\midrule
\multirow{5}{*}{\rotatebox[origin=c]{90}{\textbf{Qwen3-8B}}}
  & In-Context & \textbf{90.41} & 33.64 & 86.89 \\
  & RAG ($k=5$) & 90.35 & \textbf{35.98} & \textbf{86.94} \\
  & CD & 73.77 & 20.15 & 47.92 \\
  & Prompt Tuning & 21.93 & 10.07 & 21.88 \\
  & SHINE & 59.46 & 26.05 & 36.51 \\
\bottomrule
\end{tabular*}
\caption{
\textbf{Context-level QA performance with prompt tuning.}
We report answer F1 (\%) on SQuAD (single-hop), MuSiQue (multi-hop), and SQuAD-N. Comparisons are made within each base model. Bold indicates the highest score within each model and dataset.
}
\label{tab:prompt_tuning}
\end{table}

\subsection{Additional Baselines}
\label{sec:add_baselines}

\paragraph{Prompt tuning.}
Table~\ref{tab:prompt_tuning} extends the context-level comparison with prompt tuning, which optimizes soft prompt embeddings separately for each context. Prompt tuning achieves lower F1 scores than context distillation and LoRA generation across all three QA settings on both base models.


\subsection{Hint-Controlled Comparison}
\label{sec:hint_controlled}

We conduct an additional hint-controlled analysis using the officially released T2L checkpoint with Gemma-2-2B-it. Table~\ref{tab:hint_controlled_gap} compares the effect of adding explicit output or task hints across seven SNI tasks. The hints improve the base model by 19.12\% on average, while providing little additional benefit to T2L. Relative to the base model with hints, T2L achieves only a 1.19\% improvement, compared with 11.38\% for task-specific SFT.

\begin{table}[h]
\centering
\small
\setlength{\tabcolsep}{5pt}
\resizebox{\columnwidth}{!}{
\begin{tabular}{lrrrr}
\toprule
\textbf{Task}
& $\boldsymbol{\Delta}_{\textbf{Base}}$
& $\boldsymbol{\Delta}_{\textbf{T2L}}$
& \textbf{T2L--B+H}
& \textbf{SFT--B+H} \\
\midrule
Fallacy
& \textcolor{green!50!black}{+5.88}
& \textcolor{red}{-5.88}
& \textcolor{green!50!black}{+5.88}
& \textcolor{green!50!black}{+23.53} \\
Style
& \textcolor{green!50!black}{+65.81}
& 0.00
& \textcolor{green!50!black}{+10.26}
& \textcolor{green!50!black}{+8.97} \\
Substitute
& \textcolor{green!50!black}{+7.88}
& \textcolor{red}{-6.75}
& \textcolor{red}{-9.72}
& \textcolor{green!50!black}{+5.62} \\
Grammar
& \textcolor{green!50!black}{+32.23}
& \textcolor{red}{-2.39}
& \textcolor{green!50!black}{+4.00}
& \textcolor{green!50!black}{+3.12} \\
Paraphrase
& \textcolor{green!50!black}{+11.58}
& \textcolor{red}{-3.30}
& \textcolor{green!50!black}{+6.65}
& \textcolor{red}{-0.04} \\
BabI-Loc
& \textcolor{green!50!black}{+7.59}
& \textcolor{red}{-2.00}
& \textcolor{green!50!black}{+14.00}
& \textcolor{green!50!black}{+24.00} \\
EssTerms
& \textcolor{green!50!black}{+2.88}
& \textcolor{green!50!black}{+12.39}
& \textcolor{red}{-22.73}
& \textcolor{green!50!black}{+14.46} \\
\midrule
\textbf{Avg.}
& \textcolor{green!50!black}{+19.12}
& \textcolor{red}{-1.13}
& \textcolor{green!50!black}{+1.19}
& \textcolor{green!50!black}{+11.38} \\
\bottomrule
\end{tabular}
}
\caption{ \textbf{Hint-controlled comparison on Gemma-2-2B-it.} 
$\Delta_{\text{Base}}$ and $\Delta_{\text{T2L}}$ denote the effect of adding an explicit output or task hint to the base model and T2L adapter, respectively. B+H denotes Base+Hint, the base model with hint added to the prompt.}
\label{tab:hint_controlled_gap}
\end{table}


\subsection{Task-level Seen Results on KodCode}
\label{app:tlseenkod}
Table~\ref{tab:kodcode_subsets} reports the per-subset KodCode results underlying the aggregated KodCode score in Table~\ref{tab:task_level_seen}.

\begin{table*}[h!]
\centering
\small
\setlength{\tabcolsep}{5pt}
\renewcommand{\arraystretch}{1.1}
\resizebox{\textwidth}{!}{
\begin{tabular}{l cccccccccccc c}
\toprule
\multirow{2}{*}{\textbf{Method}}
& \multicolumn{12}{c}{\textbf{KodCode subset} (\textit{Pass@1 (\%)})}
& \multirow{2}{*}{\textbf{Avg.}} \\
\cmidrule(lr){2-13}
& Algorithm & APPS & Code Contests & Codeforces & Data Structure & Docs & Evol & Filter & LeetCode & Package & Prefill & TACO & \\
\midrule
Base
& 24.00 & 22.80 & 7.40 & 7.00 & 28.20 & 19.20 & 31.00 & 21.40 & 13.60 & 40.40 & 40.80 & 11.20 & 22.25 \\
SFT
& 43.20 & 38.00 & 23.20 & 26.00 & 66.20 & 31.80 & 56.20 & 31.40 & 31.80 & 50.20 & 64.60 & 25.80 & 40.70 \\
ICL (5-shot)
& 24.26{\tiny$\pm$2.54} & 25.10{\tiny$\pm$2.28} & 10.14{\tiny$\pm$0.96} & 8.86{\tiny$\pm$1.09} & 32.26{\tiny$\pm$5.81} & 21.86{\tiny$\pm$1.10} & 37.98{\tiny$\pm$3.79} & 22.78{\tiny$\pm$1.36} & 16.72{\tiny$\pm$3.23} & 42.44{\tiny$\pm$1.33} & 48.84{\tiny$\pm$4.50} & 14.26{\tiny$\pm$1.57} & 25.46{\tiny$\pm$1.03} \\
DnD
& 39.24{\tiny$\pm$0.46} & 38.00{\tiny$\pm$0.40} & 20.88{\tiny$\pm$0.50} & 21.76{\tiny$\pm$0.38} & 52.28{\tiny$\pm$0.59} & 24.12{\tiny$\pm$0.30} & 54.80{\tiny$\pm$0.42} & 27.84{\tiny$\pm$0.36} & 27.32{\tiny$\pm$0.48} & 48.52{\tiny$\pm$0.66} & \underline{62.52}{\tiny$\pm$0.54} & \underline{24.60}{\tiny$\pm$0.00} & 36.82{\tiny$\pm$0.07} \\
T2L
& \underline{42.56}{\tiny$\pm$1.26} & \underline{38.80}{\tiny$\pm$0.24} & \underline{21.96}{\tiny$\pm$0.59} & \textbf{23.00}{\tiny$\pm$0.51} & \underline{60.20}{\tiny$\pm$0.45} & \underline{27.20}{\tiny$\pm$0.57} & \underline{56.16}{\tiny$\pm$1.05} & \underline{29.36}{\tiny$\pm$0.38} & \underline{30.08}{\tiny$\pm$0.81} & \underline{49.52}{\tiny$\pm$0.54} & 62.28{\tiny$\pm$0.58} & 23.68{\tiny$\pm$0.58} & \underline{38.73}{\tiny$\pm$0.28} \\
LoRAGen
& \textbf{42.76}{\tiny$\pm$0.71} & \textbf{39.36}{\tiny$\pm$0.77} & \textbf{24.64}{\tiny$\pm$0.46} & \underline{22.84}{\tiny$\pm$0.78} & \textbf{66.12}{\tiny$\pm$1.01} & \textbf{27.56}{\tiny$\pm$0.38} & \textbf{57.12}{\tiny$\pm$0.86} & \textbf{30.56}{\tiny$\pm$0.26} & \textbf{31.56}{\tiny$\pm$0.79} & \textbf{51.88}{\tiny$\pm$0.88} & \textbf{63.96}{\tiny$\pm$0.43} & \textbf{25.12}{\tiny$\pm$0.50} & \textbf{40.29}{\tiny$\pm$0.11} \\
\bottomrule
\end{tabular}
}
\caption{
\textbf{Task-level LoRA generation on the 12 KodCode subsets (Qwen3-1.7B-Base).}
Each subset is evaluated on 500 test problems. SFT is one adapter of the task-specific pool. ICL places five input--output examples from the training set in the prompt; mean$\pm$std is over 10 non-overlapping sets of five examples. For the generators, mean$\pm$std is over five generated adapters per subset. Bold and underline mark the best and second-best results excluding Base and SFT. Avg.\ is the mean over the 12 subsets (its $\pm$ is the std of the 12-subset mean across example sets or adapters) and corresponds to the KodCode column of Table~\ref{tab:task_level_seen}.
}
\label{tab:kodcode_subsets}
\end{table*}


\subsection{Generative Adapter on Qwen3-8B}
\label{app:ga_qwen}

\begin{figure*}[t]
\centering
\includegraphics[width=\textwidth]{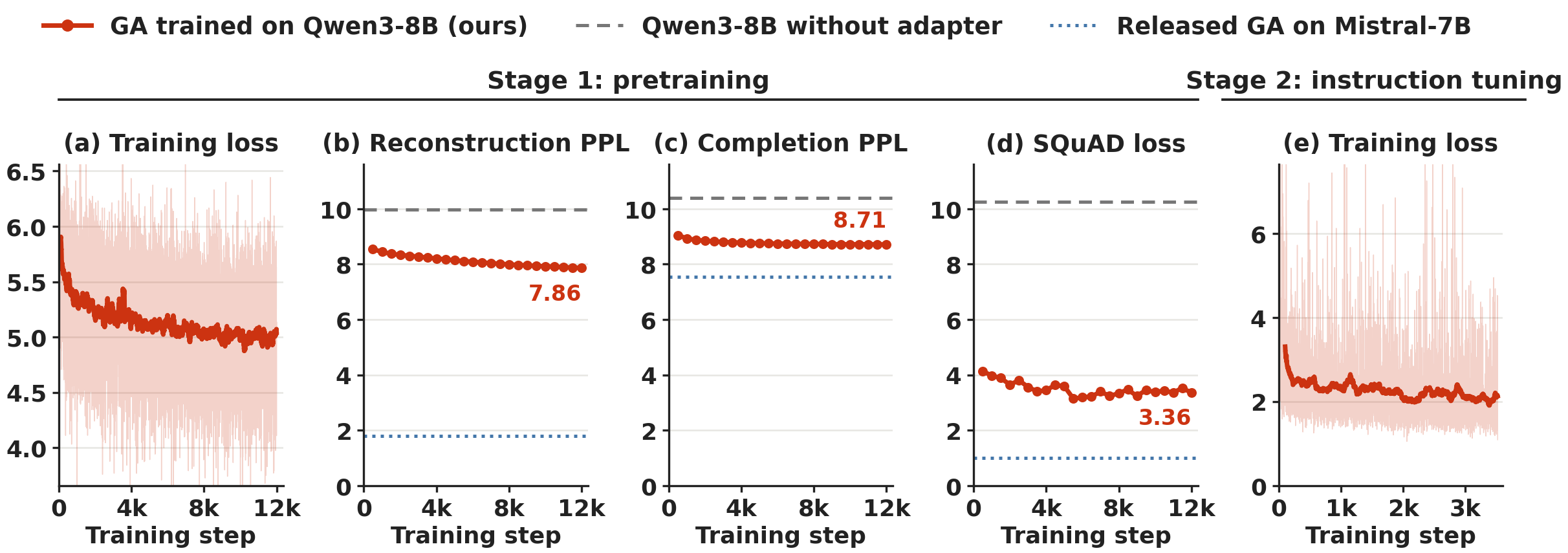}
\caption{
\textbf{Two-stage training of Generative Adapter on Qwen3-8B.}
\textbf{(a--d)} Pretraining loss, reconstruction perplexity, completion perplexity, and SQuAD loss.
\textbf{(e)} Training loss during instruction tuning.
}
\label{fig:ga_qwen_training}
\end{figure*}

We attempt to retrain Generative Adapter on Qwen3-8B to enable a matched-base comparison with SHINE. We follow its two-stage training procedure, consisting of pretraining and instruction fine-tuning. Figure~\ref{fig:ga_qwen_training} shows that the training losses decrease across both stages, but the reconstruction and completion perplexities remain substantially higher than those of the released Generative Adapter checkpoint on Mistral-7B.

\begin{figure}[h!]
\centering
\includegraphics[width=\columnwidth]{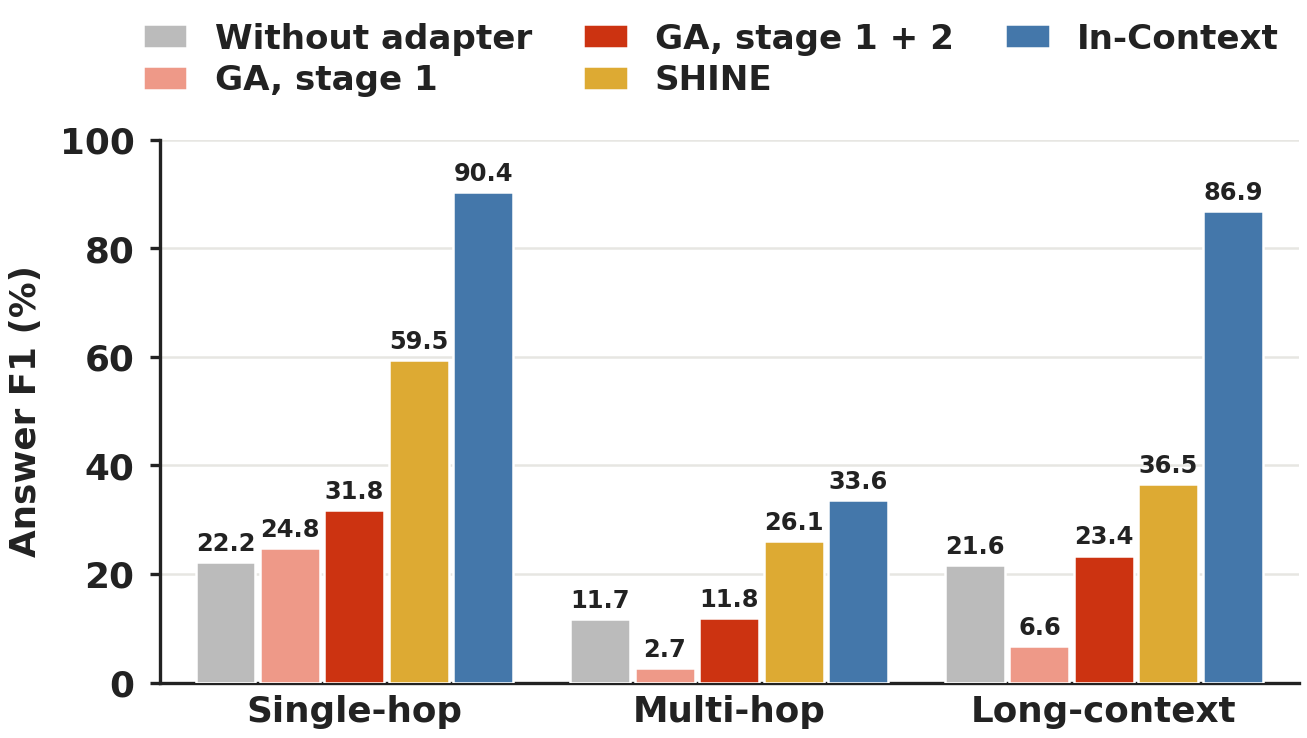}
\caption{
\textbf{Generative Adapter performance on Qwen3-8B.}
Answer F1 (\%) on SQuAD, MuSiQue, and SQuAD-N after pretraining and instruction tuning, compared with the base model, SHINE, and in-context inference.
}
\label{fig:ga_qwen_results}
\end{figure}

After both training stages, Generative Adapter reaches 31.8\%, 11.8\%, and 23.4\% F1 on single-hop, multi-hop, and long-context QA, respectively (Figure~\ref{fig:ga_qwen_results}). These scores remain substantially below SHINE on the same base model. However, we cannot determine whether this gap reflects architectural differences or limitations in our retraining of Generative Adapter. We therefore exclude this comparison from the main evaluation and use the released Generative Adapter checkpoint on Mistral-7B instead.


\subsection{Context-level Efficiency with Generative Adapter}
\label{app:context_efficiency_ga}

\begin{figure*}[t]
\centering
\includegraphics[width=\textwidth]{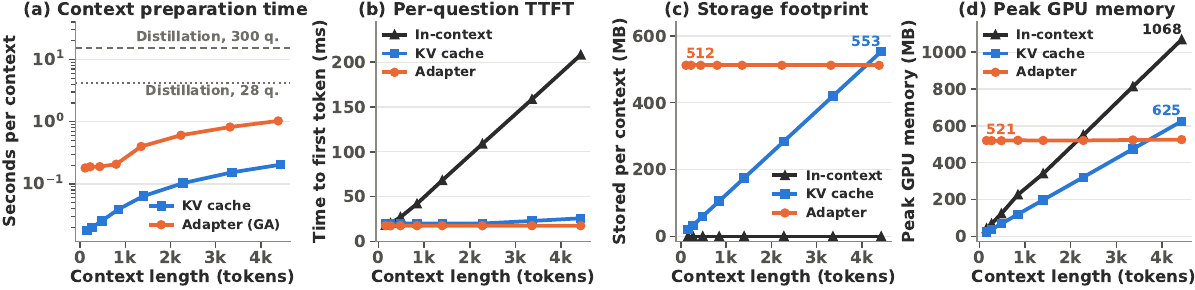}
\caption{
\textbf{Context-level adaptation efficiency with Generative Adapter on Mistral-7B.}
\textbf{(a)} One-time cost of preparing each context.
\textbf{(b)} Time to first token (TTFT) per question.
\textbf{(c)} Storage footprint per context.
\textbf{(d)} Peak GPU memory during inference.
\emph{Generative Adapter provides low-latency context reuse without per-context optimization.}
}
\label{fig:context_efficiency_ga}
\end{figure*}

Figure~\ref{fig:context_efficiency_ga} reports the context-level efficiency of Generative Adapter on Mistral-7B using the same evaluation protocol as the SHINE analysis in the main text. The results provide an additional view of context preparation, per-question latency, storage, and inference memory for context-level LoRA generation.

\begin{table}[t]
\centering
\resizebox{\columnwidth}{!}{%
\begin{tabular}{llcccc}
\toprule
Model & Method & Math & Commonsense & Code & Avg. \\
\midrule
\multirow{6}{*}{Qwen3-8B-Base}
& Base & 66.15 & 61.00 & 36.02 & 54.39 \\
& SFT & 81.11 & 87.11 & 48.48 & 72.23 \\
& ICL (5-shot) & 75.82 & 83.59 & 34.49 & 64.63 \\
& DnD & 67.74 & 83.65 & 44.58 & 65.32 \\
& T2L & 77.31 & 85.36 & 45.66 & 69.44 \\
& LoRAGen & 81.31 & 86.90 & 48.86 & 72.36 \\
\midrule
\multirow{6}{*}{Gemma-4-E4B-it}
& Base & 70.59 & 78.31 & 46.92 & 65.27 \\
& SFT & 74.05 & 83.66 & 46.80 & 68.17 \\
& ICL (5-shot) & 70.03 & 80.82 & 35.92 & 62.26 \\
& DnD & 69.94 & 83.03 & 47.12 & 66.70 \\
& T2L & 73.34 & 81.25 & 42.12 & 65.57 \\
& LoRAGen & 73.76 & 83.92 & 47.20 & 68.29 \\
\bottomrule
\end{tabular}%
}
\caption{Task-level LoRA generation on Qwen3-8B-Base and Gemma-4-E4B-it.}
\label{tab:larger_models}
\end{table}

\subsection{Larger Base Model and Different Model Family}
\label{app:larger_models}

To demonstrate the generalizability of our findings, we further evaluate on 6 tasks spanning all 3 domains, including MATH, MathQA, PIQA, ECQA, LeetCode, and Algorithm datasets.
Our additional results in Table~\ref{tab:larger_models} show that the takeaways still hold on Qwen3-8B-Base~\citep{qwen3} and Gemma-4-E4B-it~\citep{gemmateam2026gemma4}.
On Qwen3-8B-Base and Gemma-4-E4B-it, LoRAGen matches the performance of SFT, and all methods outperform ICL on average.
LoRAGen reaches 72.36\% on average, compared with 72.23\% for SFT and 64.63\% for 5-shot ICL.
Generalization to unseen SNI tasks remains limited.
On Qwen3-8B-Base, all generators improve over the base model on unseen SNI tasks but remain far below task-specific SFT (Table~\ref{tab:larger_models_sni}).
These results are consistent with Table~\ref{tab:t2l_setting}.

\begin{table}[t]
\centering
\small
\begin{tabular}{lcc}
\toprule
Method & SNI Seen & SNI Unseen \\
\midrule
Base & 41.74 & 45.68 \\
SFT & 86.58 & 80.69 \\
DnD & 60.82 & 57.73 \\
T2L & 70.22 & 64.60 \\
LoRAGen & 73.46 & 57.82 \\
\bottomrule
\end{tabular}
\caption{Generalization to unseen SNI tasks on Qwen3-8B-Base.}
\label{tab:larger_models_sni}
\end{table}


\subsection{Unified Comparison of Context-level LoRA Generation}
\label{app:context_same_backbone}

We run SHINE~\citep{shine} and Doc-to-LoRA~\citep{doc2lora} on Mistral-7B-Instruct~\citep{mistral7b} compared with GA and 3 baselines on the same backbone.
Table~\ref{tab:context_same_backbone} shows that SHINE and Doc-to-LoRA fall below GA, RAG, and ICL on all 3 datasets.

\begin{table}[t]
\centering
\resizebox{\columnwidth}{!}{%
\begin{tabular}{lccc}
\toprule
Method & Single-hop & Multi-hop & SQuAD-N \\
\midrule
ICL & 61.83 & 19.43 & 56.15 \\
RAG ($k=5$) & 61.06 & 19.95 & 55.86 \\
CD & 56.45 & 12.14 & 34.51 \\
GA & 56.94 & 15.21 & 40.25 \\
SHINE & 46.59 & 14.00 & 29.64 \\
Doc-to-LoRA & 46.25 & 10.53 & 21.74 \\
\bottomrule
\end{tabular}%
}
\caption{Context-level LoRA generation on Mistral-7B-Instruct.}
\label{tab:context_same_backbone}
\end{table}


\subsection{Scaling the Number of SNI Training Tasks}
\label{app:sni_scaling}

In Table~\ref{tab:sni_scaling}, as the number of training tasks increases from 75 to 220, T2L improves from 51.57\% to 54.10\% and LoRAGen improves from 40.83\% to 42.20\% on unseen SNI tasks.
Moreover, LoRAGen improves from 51.64\% to 60.53\% on the unseen benchmarks.
Thus, increasing the number of SNI training tasks improves generalization to unseen SNI tasks, and this improvement extends to the unseen benchmarks for LoRAGen.

\begin{table}[t]
\centering
\resizebox{\columnwidth}{!}{%
\begin{tabular}{ccccc}
\toprule
\multirow{2}{*}{\# SNI tasks} & \multicolumn{2}{c}{SNI Unseen} & \multicolumn{2}{c}{Unseen Bench.} \\
\cmidrule(lr){2-3} \cmidrule(lr){4-5}
& T2L & LoRAGen & T2L & LoRAGen \\
\midrule
75 & 51.57 & 40.83 & 46.48 & 51.64 \\
150 & 53.30 & 41.58 & 41.77 & 57.35 \\
220 & 54.10 & 42.20 & 46.55 & 60.53 \\
\bottomrule
\end{tabular}%
}
\caption{Effect of the number of SNI training tasks on generalization.}
\label{tab:sni_scaling}
\end{table}

\subsection{Parameter-space Similarity of Generated Adapters}
\label{app:param_similarity}

We add a parameter-space similarity analysis in Table~\ref{tab:param_similarity}.
SFT adapters differ significantly, while T2L and DnD generate nearly identical adapters under matched, mismatched, and random inputs.
This demonstrates that T2L and DnD cannot follow conditions effectively.

\begin{table}[t]
\centering
\resizebox{\columnwidth}{!}{%
\begin{tabular}{lccc}
\toprule
Method & Matched vs. matched & Matched vs. mismatched & Matched vs. random \\
\midrule
SFT (reference) & -- & 0.054 & -- \\
DnD & 1.000 & 1.000 & 1.000 \\
T2L & 0.974 & 0.958 & 0.935 \\
\bottomrule
\end{tabular}%
}
\caption{Parameter-space similarity of generated adapters.}
\label{tab:param_similarity}
\end{table}

\subsection{Density Study on 14 DBpedia Classes}
\label{app:density_14}

We extend our density study to all 14 DBpedia classes and construct 1,001 tasks, with 80 tasks held out for evaluation.
The result in Table~\ref{tab:density_14} is consistent with Figure~\ref{fig:density_curve}.

\begin{table}[t]
\centering
\small
\begin{tabular}{ccc}
\toprule
Density & T2L & LoRAGen \\
\midrule
50\% & 98.5 & 84.7 \\
92\% & 98.3 & 93.5 \\
\bottomrule
\end{tabular}
\caption{Density study on 14 DBpedia classes.}
\label{tab:density_14}
\end{table}

\subsection{Training and Generation Cost}
\label{app:total_cost}

We expect a LoRA generator to follow a ``train-once, generate-many'' paradigm, e.g., once trained on a fixed number of tasks, it adapts to new tasks through generation without further training.
We therefore compare the training cost between the generator and per-task SFT.
The resulting percentage can be interpreted as the cost of training the generator relative to the total cost of training per-task SFT.
We provide a comparison between training SFT adapters and direct generation with DnD and LoRAGen on benchmark tasks (Table~\ref{tab:amortized_cost}).
The one-time training cost of the generator is amortized across new tasks.
This supports the ``train-once, generate-many'' paradigm.

\begin{table}[t]
\centering
\resizebox{\columnwidth}{!}{%
\begin{tabular}{lcccc}
\toprule
Method & Training on 15 tasks (GPU-h) & $N=1$ (s) & $N=5$ (s) & $N=10$ (s) \\
\midrule
SFT & 11.87 & -- & -- & -- \\
DnD & 4.08 & 0.06 & 0.31 & 0.63 \\
T2L & 3.26 & 0.36 & 1.81 & 3.62 \\
LoRAGen & 2.04 & 0.9 & 4.5 & 9.0 \\
\bottomrule
\end{tabular}%
}
\caption{Training cost on 15 benchmark tasks and time to generate $N$ adapters for new tasks.}
\label{tab:amortized_cost}
\end{table}


\section{Additional Discussion}
\label{sec:add_discussion}

This section discusses two directions for improving LoRA generation beyond the generator architecture: learning from better target adapters (Appendix~\ref{app:better_adapters}) and reducing the parameter generation space through target module selection (Appendix~\ref{app:target_modules}). We also review additional LoRA generation methods not included in our evaluation (Appendix~\ref{sec:related_methods}). We further compare our findings with those in prior work (Appendix~\ref{app:prior_findings}), discuss the practical meaning of seen-task results (Appendix~\ref{app:seen_task}), analyze the causes of generalization and task-conditioning failures (Appendices~\ref{app:generalization_causes} and~\ref{app:conditioning_causes}), and provide recommendations for future work (Appendix~\ref{app:future_work}).

\subsection{Learning from Better Adapters}
\label{app:better_adapters}

Existing LoRA generation methods often rely on task-specific adapters trained through supervised fine-tuning (SFT). However, these adapters do not always improve over the pretrained base model, particularly on mathematical reasoning tasks. In our experiments, SFT adapters underperform the base model on GSM8K, MATH, and MBPP~\citep{mbpp} (Table~\ref{tab:adapter_quality}).

We examine rejection fine-tuning (RFT)~\citep{rft} as an alternative for preparing target adapters. RFT trains on correct solutions sampled from the base model rather than reference solutions. Table~\ref{tab:adapter_quality} shows that RFT adapters outperform both SFT adapters and the base model on all three benchmarks. Generators trained with RFT-based supervision achieve similar performance gains, with LoRAGen reaching 76.8\% on GSM8K and 66.4\% on MATH.

These results suggest that the quality of target adapters is an important consideration when training LoRA generators. Poor generation performance may partly reflect limitations in the supervision rather than the generator architecture itself. Exploring alternative adapter training methods may therefore provide another direction for improving LoRA generation.

\begin{table}[t]
\centering
\small
\setlength{\tabcolsep}{5pt}
\resizebox{\columnwidth}{!}{%
\begin{tabular}{lccc}
\toprule
\multirow{2}{*}{\textbf{Adapter}} & \textbf{GSM8K} & \textbf{MATH} & \textbf{MBPP} \\
 & Acc (\%) $\uparrow$ & Acc (\%) $\uparrow$ & Pass@1 (\%) $\uparrow$ \\
\midrule
Base model & 73.4 & 51.8 & 68.3 \\
\midrule
SFT & 64.2 \textcolor{red!90!black}{$\downarrow$\,9.2} & 29.5 \textcolor{red!90!black}{$\downarrow$\,22.3} & 50.3 \textcolor{red!90!black}{$\downarrow$\,18.0} \\
RFT & 79.3 \textcolor{green!50!black}{$\uparrow$\,5.9} & 66.1 \textcolor{green!50!black}{$\uparrow$\,14.3} & 73.4 \textcolor{green!50!black}{$\uparrow$\,5.2} \\
\midrule
\multicolumn{4}{l}{\emph{Generated, trained with RFT-based supervision}} \\
DnD & 76.1 \textcolor{green!50!black}{$\uparrow$\,2.7} & 56.8 \textcolor{green!50!black}{$\uparrow$\,5.0} & 70.3 \textcolor{green!50!black}{$\uparrow$\,2.0} \\
T2L & 77.0 \textcolor{green!50!black}{$\uparrow$\,3.6} & 63.7 \textcolor{green!50!black}{$\uparrow$\,11.9} & 72.7 \textcolor{green!50!black}{$\uparrow$\,4.4} \\
LoRAGen & 76.8 \textcolor{green!50!black}{$\uparrow$\,3.4} & 65.2 \textcolor{green!50!black}{$\uparrow$\,13.3} & 72.8 \textcolor{green!50!black}{$\uparrow$\,4.6} \\
\bottomrule
\end{tabular}}
\caption{\textbf{Effect of adapter training methods on math and code tasks.} (Qwen3-1.7B-Base, rank-16 LoRA on all linear projections). SFT trains the adapter on the reference solutions and lowers performance below the base model. RFT trains it on solutions sampled from the model and kept if correct, and raises performance. Generators trained with RFT-based supervision achieve comparable performance on GSM8K and MATH. Arrows show the change from the base model. GSM8K and MATH follow the evaluation setting of Table~\ref{tab:task_level_seen}, and MBPP follows that of Table~\ref{tab:t2l_setting}.}
\label{tab:adapter_quality}
\end{table}

\subsection{Target Module Selection}
\label{app:target_modules}

Generating LoRA parameters for all target modules increases the output dimensionality of LoRA generators. We examine the contribution of individual modules by removing their LoRA weights from trained and generated adapters on Qwen3-1.7B-Base.

Table~\ref{tab:module_diag} shows that removing any single module changes the performance of SFT and LoRAGen by at most 1.3 percentage points. Removing all attention modules reduces accuracy by 0.8 points for SFT and 1.4 points for LoRAGen, while reducing the number of LoRA parameters from 17.4M to 11.0M. In comparison, retaining only attention modules leads to larger performance drops. 

These results suggest that MLP-only LoRA generation may offer a way to reduce the parameter generation space with limited performance loss. However, this ablation removes modules from existing adapters rather than training generators specifically for the reduced module set.

\begin{table}[h!]
\centering
\setlength{\tabcolsep}{4pt}
\resizebox{\columnwidth}{!}{%
\begin{tabular}{cccccccccccc}
\toprule
\multicolumn{4}{c}{\textbf{Attention}} & \multicolumn{3}{c}{\textbf{MLP}} & \textbf{\#Params} & \multicolumn{4}{c}{\textbf{Accuracy}\,$\uparrow$} \\
\cmidrule(lr){1-4}\cmidrule(lr){5-7}\cmidrule(lr){9-12}
\texttt{q} & \texttt{k} & \texttt{v} & \texttt{o} & \texttt{gate} & \texttt{up} & \texttt{down} & (M) & SFT & DnD & T2L & LoRAGen \\
\midrule
\cmark & \cmark & \cmark & \cmark & \cmark & \cmark & \cmark & 17.4 & 81.7 & 71.3 & 80.5 & 81.3 \\
\midrule
       & \cmark & \cmark & \cmark & \cmark & \cmark & \cmark & 15.6 & 81.6 & 70.6 & 80.4 & 81.1 \\
\cmark &        & \cmark & \cmark & \cmark & \cmark & \cmark & 16.1 & 81.3 & 72.0 & 80.5 & 81.1 \\
\cmark & \cmark &        & \cmark & \cmark & \cmark & \cmark & 16.1 & 81.8 & 71.2 & 80.5 & 81.2 \\
\cmark & \cmark & \cmark &        & \cmark & \cmark & \cmark & 15.6 & 81.4 & 70.5 & 80.4 & 80.7 \\
\cmark & \cmark & \cmark & \cmark &        & \cmark & \cmark & 13.8 & 80.8 & 70.8 & 74.2 & 80.0 \\
\cmark & \cmark & \cmark & \cmark & \cmark &        & \cmark & 13.8 & 81.5 & 70.6 & 80.4 & 81.0 \\
\cmark & \cmark & \cmark & \cmark & \cmark & \cmark &        & 13.8 & 81.2 & 71.2 & 80.4 & 80.9 \\
\midrule
\cmark & \cmark & \cmark & \cmark &        &        &        & 6.4  & 79.2 & 69.4 & 64.7 & 78.2 \\
       &        &        &        & \cmark & \cmark & \cmark & 11.0 & 80.9 & 69.6 & 79.9 & 79.9 \\
\bottomrule
\end{tabular}}
\caption{
\textbf{Target-module ablation.}
Results use Qwen3-1.7B-Base with rank-16 LoRA across seven modules and 28 layers. Check marks indicate retained LoRA weights, and unchecked modules are removed across all layers. \#Params denotes the remaining LoRA parameters in millions. Accuracy is averaged over ART, PIQA, ECQA, and e-SNLI.
}
\label{tab:module_diag}
\end{table}

\subsection{Related Methods}
\label{sec:related_methods}

ORAL~\citep{oral} and ICM-LoRA~\citep{icmlora} introduce alternative task-level architectures, including diffusion- and variational-based designs, and Doc-to-LoRA~\citep{doc2lora} maps an input context into LoRA parameters through a hypernetwork. All three fall into the two settings covered by the five methods we analyze. We restrict the evaluation to one representative method per design choice so that the conclusions are not confounded by closely related variants.

\subsection{Comparison with Findings in Prior Work}
\label{app:prior_findings}

Our analysis does not simply repeat existing experiments and report their results.
We directly compare the findings of T2L~\citep{t2l}, SHINE~\citep{shine}, and GA~\citep{genadapter} with our findings in Table~\ref{tab:prior_findings}.

\begin{table*}[t]
\centering
\small
\resizebox{\textwidth}{!}{%
\begin{tabular}{p{0.12\textwidth}p{0.36\textwidth}p{0.44\textwidth}}
\toprule
Category & Findings of T2L, SHINE, and GA & Our findings \\
\midrule
\multirow{4}{*}{Task-level}
& On the same benchmarks, T2L shows that its generated adapters outperform the base model.
& T2L, DnD, and LoRAGen are directly comparable; LoRAGen and T2L achieve comparable performance to task-specific SFT and outperform 5-shot ICL. \\
\cmidrule(l){2-3}
&
& Under a unified setting, generalization to unseen tasks is limited and inconsistent across methods; T2L achieves the best performance on unseen SNI tasks, and LoRAGen achieves the best performance on the 10 unseen benchmarks. \\
\cmidrule(l){2-3}
&
& T2L and DnD do not follow their task conditions. \\
\cmidrule(l){2-3}
&
& SFT on reference solutions fails on math reasoning tasks, and RFT gives better target adapters. \\
\midrule
\multirow{2}{*}{Context-level}
& SHINE and GA are compared with weak baselines, such as per-context SFT, and outperform them.
& Compared with strong baselines such as RAG and context distillation; context-level LoRA generation only demonstrates basic functionality. \\
\cmidrule(l){2-3}
& SHINE shows that it adapts much faster than SFT, and GA shows a reduction in computation and memory cost over In-Context inference.
& Generators achieve better context preparation time, TTFT, storage efficiency, and GPU memory efficiency compared with CD, In-Context inference, and KV caching. \\
\bottomrule
\end{tabular}%
}
\caption{Comparison between findings reported in prior work and our findings.}
\label{tab:prior_findings}
\end{table*}

\subsection{Practical Meaning of Seen-task Results}
\label{app:seen_task}

Although LoRA generation is expected to match SFT on seen tasks, we gain three new insights with fine-grained analysis: 1) \textbf{quantification} of this result provides insights into exact time when LoRA generation matches SFT, 2) \textbf{tendency} that generated adapters become worse as the number of tasks grows on seen tasks, 3) matching SFT on average does not guarantee \textbf{task-condition following}.
These critical intuitions are not covered by prior works, due to the lack of large-scale, unified, and quantitative experiments on both the 20 benchmark tasks and the 220 SNI tasks.
Moreover, the seen-task results have practical meaning for both application and analysis.

\noindent\textbf{Application.}
\begin{itemize}
    \item The number of publicly available adapters is rapidly growing~\citep{horwitz2025learning}, and recent work identifies the issue of finding suitable models and studies LoRA retrieval~\citep{horwitz2025learning,zhao-etal-2024-loraretriever}. In this case, LoRA generation can serve as an alternative for compressing many adapters~\citep{t2l}, and the seen-task results measure the quality of compression.
    \item On-device storage is limited to keep a separate adapter for every task~\citep{shenaj-etal-2026-k}. A LoRA generator deployed on the device replaces the adapters of all trained tasks with a single model, which requires reliable generation on seen tasks.
\end{itemize}
The larger gap comes from a more complex parameter distribution. With 220 SNI tasks, the generator needs to learn more complex parameter distributions than with the 20 benchmark tasks.

\noindent\textbf{Analysis.}
\begin{itemize}
    \item Seen-task generation is not guaranteed to be reliable. Our experimental results show that T2L and LoRAGen are comparable to SFT on the 20 seen tasks in Table~\ref{tab:task_level_seen}, but they fall far below SFT on the 220 SNI tasks in Table~\ref{tab:t2l_setting}.
    \item The results can be used to diagnose generalization and memorization. Seen-task results can be used to analyze whether a generator learns task-specific adapters or memorizes its training adapters~\citep{Zeng_2026_CVPR}.
\end{itemize}

\subsection{Causes of Generalization Failures}
\label{app:generalization_causes}

Based on our experiments, we summarize and hypothesize the cause of generalization failures in two aspects.

\noindent\textbf{Insufficient training-task diversity.}
From Appendix~\ref{app:sni_scaling}, we observe that generalization to unseen SNI tasks improves as the number of SNI training tasks grows, e.g., T2L from 51.57\% to 54.10\%.
Thus, scaling the number of tasks and ensuring the diversity of training tasks are important for improving generalization.

\noindent\textbf{Lack of a paradigm designed for LoRA generation.}
Existing LoRA generation methods directly adopt architectures and training objectives from computer vision.
For example, LoRA parameters are compressed with a naive VAE and trained with reconstruction loss, while LoRAGen~\citep{huang2026loragen} designed a novel loss function, which matches the direction and magnitude of weight updates.
Future work can consider learning a distribution over adapters for each task.
The generator reparameterizes the A and B matrices with mean and variance, and is trained with a distributional loss such as KL divergence.

\subsection{Causes of Task-conditioning Failures}
\label{app:conditioning_causes}

We summarize the cause of task-conditioning failure in three aspects.

\noindent\textbf{Shortcut learning.}
Shortcut learning can happen where the generator mainly learns the general knowledge across tasks to optimize the training loss, such as task format, instead of using the task-specific conditions.
In Appendix~\ref{sec:hint_controlled}, our experiments show that SNI tasks share common behaviors, such as the output format.
This makes the task condition less effective in controlling the generation.
A possible improvement is to make the updates of target adapters less related to the shared behaviors.

\noindent\textbf{The conditioning signal is ambiguous.}
Generating adapters directly from natural language descriptions may be too ambitious as a first step.
Natural language has an inherent limitation as a conditioning signal, since a short description cannot fully express which abilities a task requires.
Future work can consider exploring the use of data samples as the conditioning signal.

\noindent\textbf{The mapping from task conditions to adapters is under-constrained.}
Existing loss functions in LoRA generation may provide limited guidance for the generator to learn the correspondence between adapters and their associated task conditions.
Most existing LLMs may face challenges in fully capturing the information encoded in parameters.
An explicit text-weight alignment with GRPO~\citep{shao2024deepseekmath} or a contrastive loss~\citep{pmlr-v139-radford21a} may potentially mitigate the task-condition following issue.

\subsection{Recommendations for Future Work}
\label{app:future_work}

We recommend: 1) improving the diversity of training tasks, such as scaling the number of tasks, 2) designing loss functions dedicated to LoRA generation, such as a distributional loss that learns a distribution over adapters for each task, 3) reducing shortcut learning, such as training all target adapters with RFT to make their updates less related to the shared behaviors, 4) improving the conditioning signal, such as using data samples as the condition, and 5) improving the text-weight alignment.

\section{Terminology}
\label{sec:terminology}

This section defines the key terms used throughout the paper.

\paragraph{LoRA generation.} Producing the weights of a LoRA adapter directly from an input condition through a single forward pass of a trained generator, without running gradient-based optimization on the target task.

\paragraph{Task-level and context-level generation.} The two settings we analyze, distinguished by what the generator reads. Task-level generation takes a description of the task or a batch of data samples from it, and produces an adapter for that task. Context-level generation takes a specific document or passage and produces an adapter that stores its content, so the model can answer questions about it without the passage in the prompt.

\paragraph{Hypernetwork.} A network trained to output the weights of another network. In LoRA generation, the hypernetwork is trained separately from the base model and emits the LoRA A and B matrices. Its architecture varies across methods, from an MLP in T2L to a convolutional decoder in DnD and a Transformer in SHINE.

\paragraph{Fast-weight generator.} A lightweight module attached to each layer of the base model that maps the layer's own hidden states to a weight update for that layer. 

\paragraph{Training objectives.}
LoRA generators can be trained through parameter reconstruction, weight-space supervision, or downstream task loss. Parameter reconstruction directly matches generated LoRA factors with reference adapters. Weight-space supervision compares the full weight updates induced by generated and reference adapters, avoiding ambiguity from equivalent LoRA factorizations. Downstream task loss trains the generator through the predictions of the adapted base model without requiring reference adapters.

\paragraph{Task-condition following.}
The extent to which a generated adapter reflects its conditioning task. We examine this by comparing downstream performance under matched, mismatched, and random conditioning inputs, and by evaluating whether the adapter generated for a task achieves the highest performance on that task among adapters generated for different tasks.

\paragraph{Context-level baselines.}
In-Context inference provides the full context in the prompt when answering questions. Retrieval-augmented generation (RAG) retrieves relevant passages from the context and includes them in the prompt. Context distillation (CD) trains a context-specific LoRA adapter using synthetic question-answer pairs, allowing the adapted model to answer questions without the original context at inference time.

\paragraph{Instruction fine-tuning (IFT).} The second training stage used by context-level methods. After pretraining the generator to reconstruct the input context, the generator is fine-tuned on pairs of context and instruction, where it produces weights from the context and the adapted model is supervised to answer the instruction correctly.

\end{document}